\pdfoutput=1
\documentclass[10pt,twocolumn,letterpaper]{article}

\usepackage[utf8]{inputenc}
\usepackage[T1]{fontenc}
\usepackage{times}
\usepackage{amssymb}
\usepackage{microtype}
\usepackage[top=0.72in, bottom=0.74in, left=0.62in, right=0.62in, columnsep=0.24in, headheight=20pt, headsep=10pt]{geometry}
\usepackage{titlesec}
\usepackage{fancyhdr}
\usepackage{enumitem}
\usepackage{amsmath}
\usepackage{graphicx}
\usepackage{booktabs}
\usepackage{multirow}
\usepackage[table]{xcolor}
\usepackage{caption}
\usepackage{subcaption}
\usepackage{float}
\usepackage{placeins}

\usepackage[numbers,sort&compress]{natbib}
\usepackage[colorlinks=true, linkcolor=black, citecolor=black, urlcolor=black]{hyperref}
\hypersetup{
  pdftitle={ASUKA: Aligned Semantics and Unified Karyology Architecture for Pathology-Grounded Coarse-to-Fine Nuclei Instance Segmentation},
  pdfauthor={Junhao Peng, Jun Shi, Yichen Wang, Xiaodong Yue, Liyan Ma, Hexiang Mao, Wenhua Zhang}
}

\definecolor{rowtint}{RGB}{241, 246, 252}
\definecolor{oracletint}{RGB}{248, 249, 250}

\titleformat{\section}{\large\bfseries}{\thesection.}{0.5em}{}
\titleformat{\subsection}{\normalsize\bfseries}{\thesubsection}{0.45em}{}
\titleformat{\subsubsection}{\small\bfseries\itshape}{\thesubsubsection}{0.4em}{}
\titlespacing*{\section}{0pt}{6.8pt plus 1.5pt minus 1.5pt}{3pt plus 0.8pt minus 0.8pt}
\titlespacing*{\subsection}{0pt}{5pt plus 1pt minus 1pt}{2.2pt plus 0.6pt minus 0.6pt}
\titlespacing*{\subsubsection}{0pt}{3.5pt plus 0.8pt minus 0.8pt}{1pt plus 0.4pt minus 0.4pt}

\renewcommand{\headrulewidth}{0.4pt}
\renewcommand{\headrule}{\hbox to\headwidth{\color{black}\leaders\hrule height \headrulewidth\hfill}}
\fancypagestyle{firstpage}{
  \fancyhf{}
  \renewcommand{\headrulewidth}{0pt}
  \cfoot{\footnotesize\thepage}
}

\newcommand{\method}{\textsc{ASUKA}}
\newcommand{\ph}{--}
\newcommand{\best}[1]{\textbf{#1}}
\newcommand{\second}[1]{\underline{#1}}

\makeatletter
\newcommand{\affiliation}[1]{\gdef\@affiliation{#1}}
\gdef\@affiliation{}
\renewcommand{\maketitle}{%
  \vspace{-1.3em}%
  \begin{center}%
    {\Large\bfseries \@title \par}%
    \vspace{0.6em}%
    {\normalsize\def\and{\quad}\@author \par}%
    \ifx\@affiliation\@empty\else
      \vspace{0.25em}%
      {\small \@affiliation \par}%
    \fi
    \vspace{0.45em}%
  \end{center}%
}
\renewenvironment{abstract}{%
  \begin{quote}\vspace{-0.35em}\noindent\footnotesize\textbf{Abstract.}\ %
}{%
  \vspace{0.2em}\end{quote}\vspace{0.35em}%
}
\makeatother

\title{ASUKA: Aligned Semantics and Unified Karyology Architecture for Pathology-Grounded Coarse-to-Fine Nuclei Instance Segmentation}
\author{Junhao Peng \and Jun Shi \and Yichen Wang \and Xiaodong Yue \and Liyan Ma \and Hexiang Mao \and Wenhua Zhang}
\date{}

\begin{document}

\twocolumn[{%
  \begin{@twocolumnfalse}
    \maketitle
    \begin{abstract}
    Computational pathology requires isolating query-specific cell nuclei---e.g., lymphocytes inside tumor nests or malignant nuclei outside necrosis---from H\&E histology images and natural-language queries. Closed-taxonomy segmenters rely on fixed taxonomies and privileged test-time tissue maps, whereas language-guided segmenters struggle in dense cellular scenes and collapse under unseen paraphrasing. We trace this ceiling to two bottlenecks: (i) natural-image encoders suffer a cytological--architectural gap, causing nuclear confusion and tissue blindness; and (ii) monolithic text conditioning memorizes surface templates, inducing spatial-relation reversals and tissue hallucinations on unseen wording. We propose ASUKA, an end-to-end architecture for semantics-guided spatial nuclei instance segmentation. Visually, Dual-Scale Pathology-Grounded Visual Representation fuses 40x cellular fidelity (layer-wise fine-tuned Phikon-v2 over overlapping raised-cosine tiles) with 20x mesoscale tissue context, a high-frequency spatial prior stem, and a zero-inference-cost auxiliary compartment head. Semantically, Coarse-to-Fine Dual-Branch Semantic Guidance uses a span-supervised gated role reader with a frozen no-tissue anchor to factorize queries into cell, tissue, and relation slots, driving coarse regional FiLM memory alignment and fine per-query role cross-attention. On paired seen/unseen PUMA melanoma benchmarks (plus an aligned PanopTILs breast cancer protocol) across three frozen text encoders (Qwen2.5-7B, CLIP ViT-L/14, MedSigLIP-448), ASUKA reaches 0.503 qF1@0.5 / 0.628 qAP50 on seen queries (matching or surpassing the GT-tissue Oracle) and 0.479 qF1@0.5 / 0.427 qPQ@0.5 on unseen queries (-1.3 pp drop), outperforming the strongest language-guided baseline by +17.7 pp Unseen qF1@0.5 without test-time tissue maps.
    \end{abstract}
  \end{@twocolumnfalse}
}]
\thispagestyle{firstpage}

\section{Introduction}
\label{sec:intro}

\begin{figure}[t]
  \centering
  \includegraphics[width=\linewidth]{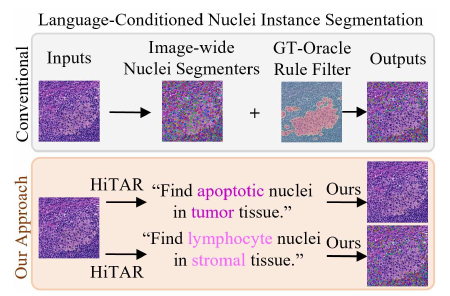}
  \caption{\textbf{Language-conditioned spatial nuclei instance segmentation.} \emph{Top:} Conventional pipelines segment all nuclei and depend on a privileged ground-truth (GT) tissue map and Oracle rule filter at test time. \emph{Bottom:} Our end-to-end approach receives only the H\&E ROI and natural-language prompt, directly returning query-matched nucleus instances without any test-time tissue mask or external filter.}
  \label{fig:intro}
\end{figure}

Quantitative histopathology rarely reduces to detecting every nucleus indiscriminately. Routine diagnostic and biomarker workflows---such as quantifying tumor-infiltrating lymphocytes (TILs) inside malignant nests, measuring stromal histiocytes, or excluding necrotic zones and benign epidermis---pose \emph{query-conditioned} requests combining a target cell type (or broad lineage) with a tissue compartment and a spatial inclusion or exclusion relation. The model must return an instance-indexed set of individual nuclei simultaneously satisfying both cytological identity and spatial context (Figure~\ref{fig:intro}).

Existing paradigms leave a wide gap on this task. First, \emph{closed-taxonomy nuclei segmenters}---such as HoVer-Net~\cite{graham2019hovernet}, CellViT~\cite{horst2024cellvit}, and native MaskDINO~\cite{li2023maskdino}---produce a fixed-class image-wide inventory and rely on external class-projection scripts plus privileged ground-truth tissue masks (an ``Oracle'' filter) at inference time. Without test-time tissue maps, class-only filtering cannot separate, for instance, lymphocytes inside tumor from those in stroma, producing high spatial rule violations and false positives on negative queries. Second, \emph{language-guided segmentation models} provide a direct image-plus-prompt interface, yet fail under dense cellular scenes and unseen phrasing. Referring segmenters (CRIS~\cite{wang2022cris}, LAVT~\cite{yang2022lavt}, ReLA~\cite{liu2023gres}) collapse touching nuclei into a single foreground mask without instance identities, while open-vocabulary and generalist models (OpenSeeD~\cite{zhang2023openseed}, GLEE-Plus~\cite{wu2024glee}, SAM3~\cite{carion2025sam3}, Grounded-SAM2~\cite{ren2024groundedsam}, BiomedParse~\cite{zhao2025biomedparse}) overfit seen templates and drop $10\text{--}26$\,pp in query-level F1 when clinical prompts are paraphrased.

Diagnosing why even equipping modern query-based instance segmenters (e.g., MaskDINO~\cite{li2023maskdino}) with text conditioning underperforms reveals \textbf{two orthogonal bottlenecks}:
\begin{enumerate}[leftmargin=1.25em, itemsep=1.5pt, topsep=2pt]
  \item \textbf{Visual representation bottleneck --- cytological--architectural blindness of generic encoders.} Query-based instance segmenters typically rely on COCO-pretrained hierarchical visual encoders (such as MaskDINO's native Swin-L~\cite{liu2021swin}) optimized for natural-scene objectness rather than nuclear chromatin texture or tissue architecture. On H\&E microscopy, capacity scaling saturates (halving Swin-L to Swin-B leaves unseen F1 unchanged), fine-grained cytological confusion drives over half of seen false positives, and latent features exhibit acute tissue blindness---misclassifying most epidermal regions as tumor and failing on necrosis and vessels.
  \item \textbf{Semantic conditioning bottleneck --- template memorization under entangled text features.} Injecting monolithic sentence vectors or unconstrained token sequences induces shortcut memorization of surface syntax. Under lexical substitution, clause inversion, or free-form clinical phrasing, entangled embeddings trigger inclusion/exclusion polarity reversals, subword hijacking, and spurious tissue hallucinations on unconstrained cell queries.
\end{enumerate}

To resolve both bottlenecks from first principles, we propose \textbf{\method}, a unified end-to-end architecture for semantics-guided spatial nuclei instance segmentation requiring zero test-time tissue privilege. Visually, we formulate a \textbf{Dual-Scale Pathology-Grounded Visual Representation} encoder that resolves the trade-off between cellular resolution and tissue context: full-parameter layer-wise fine-tuning (LLRD) of Phikon-v2 (ViT-L/16)~\cite{filiot2024phikonv2} over overlapping $40\times$ tiles unified via differentiable 2D raised-cosine synthesis, paired with a shared $20\times$ mesoscale context view and a lightweight high-frequency spatial prior stem strictly at strides $4$ and $8$ to preserve $10\text{--}25$\,px nuclear contours. An enhanced multi-scale pyramid feeds a 5-scale pixel decoder, where a \textbf{Decoupled Auxiliary Compartment Head} attached solely to the stride-16 decoder scale injects tissue-architecture supervision during training at \emph{zero} inference cost. Semantically, we introduce \textbf{Coarse-to-Fine Dual-Branch Semantic Guidance} driven by a span-supervised gated role reader with a frozen \texttt{<no\_tissue>} anchor: after factorizing free-form clinical requests into explicit \emph{Cell}, \emph{Tissue}, and \emph{Relation} slots, a \emph{coarse-grained regional branch} applies memory-level FiLM modulation over multi-scale spatial features to steer proposal selection toward target tissue compartments and broad cellular lineages, while a \emph{fine-grained instance branch} propagates the factorized role slots via iterative per-query cross-attention across all 9 decoder layers to resolve individual touching nuclei and spatial inclusion/exclusion boundaries.

Our contributions are four-fold:
\begin{itemize}[leftmargin=1.15em, itemsep=1.5pt, topsep=2pt]
  \item \textbf{End-to-End Architecture for Semantics-Guided Spatial Nuclei Instance Segmentation:} We formulate a unified prompt-driven instance segmentation framework (\method) that directly maps an H\&E ROI and free-form clinical query to query-matched individual nucleus masks, eliminating privileged test-time tissue masks and external Oracle filters while preserving instance fidelity in dense cellular scenes.
  \item \textbf{Cytological--Architectural Visual Representation Learning for Dense Pathology:} We reveal via controlled probing and leak-free 2D t-SNE manifold analysis why generic natural-image hierarchical encoders (exemplified by native MaskDINO's Swin-L) suffer cytological confusion and tissue blindness in pathology, and introduce a \emph{Dual-Scale Pathology-Grounded Visual Encoder} uniting $40\times$ differentiable raised-cosine tile synthesis, $20\times$ mesoscale context, high-frequency stride-4/8 spatial priors, and zero-inference-cost decoupled compartment supervision.
  \item \textbf{Coarse-to-Fine Dual-Branch Semantic Guidance via Tri-Role Factorization:} We develop a dual-granularity conditioning paradigm powered by a span-supervised gated role reader with a frozen \texttt{<no\_tissue>} anchor, coupling \emph{coarse-grained regional memory modulation} (FiLM-guided spatial proposal alignment) with \emph{fine-grained instance-level relational decoding} (iterative per-query cross-attention over explicit Cell, Tissue, and Relation slots) to prevent polarity reversals and tissue hallucinations.
  \item \textbf{Abstract Clinical Prompt Protocol and Generalizable Seen/Unseen Benchmarking:} We formalize an abstract tri-role, 12-base clinical prompt protocol with strict seen/unseen vocabulary isolation on PUMA melanoma (and an aligned PanopTILs breast cancer protocol). Across three frozen text encoders, \method{} matches or surpasses privileged GT-tissue Oracles on seen queries (up to \textbf{0.503 qF1@0.5 / 0.628 qAP50}) and achieves \textbf{0.479 qF1@0.5 / 0.427 qPQ@0.5} on unseen paraphrases (\textbf{$+17.7$\,pp} Unseen qF1 over the strongest external baseline, only $-1.3$\,pp drop), with image-only visual encoding amortized across multi-query sessions.
\end{itemize}

\section{Related Work}
\label{sec:related}

\paragraph{Nuclei Instance Segmentation and Pathology Foundation Models.}
Transformer mask predictors such as Mask2Former~\cite{cheng2022mask2former} and MaskDINO~\cite{li2023maskdino} extend Mask R-CNN~\cite{he2017maskrcnn} with unified query decoding over hierarchical backbones~\cite{liu2021swin} and multi-scale deformable attention~\cite{zhu2021deformabledetr}. In digital pathology, HoVer-Net~\cite{graham2019hovernet} and CellViT~\cite{horst2024cellvit} segment crowded nuclei, while PUMA~\cite{schuiveling2025puma} and PanopTILs~\cite{liu2024panoptils} pair nuclear masks with tissue regions. Yet closed-taxonomy models always emit a fixed image-wide inventory and require privileged test-time tissue masks for spatial selection. Meanwhile, DINOv2-pretrained pathology foundation models such as Phikon-v2~\cite{filiot2024phikonv2,oquab2024dinov2} offer vastly richer cytological representations than natural-image encoders, but plain ViTs require multi-scale adaptation~\cite{li2022vitdet,chen2022vitadapter} to preserve $10\text{--}25$\,px nuclear boundaries. \method{} bridges this gap with a drop-in dual-scale Phikon-v2 + CNN spatial-prior encoder.

\paragraph{Language-Guided and Open-Vocabulary Segmentation.}
Referring methods such as CRIS~\cite{wang2022cris}, LAVT~\cite{yang2022lavt}, and ReLA~\cite{liu2023gres} map text to merged foreground masks without separating individual touching nuclei. Open-vocabulary and biomedical parsers---MDETR~\cite{kamath2021mdetr}, X-Decoder~\cite{zou2023xdecoder}, OpenSeeD~\cite{zhang2023openseed}, GLEE~\cite{wu2024glee}, Grounding DINO~\cite{liu2024groundingdino}, Grounded-SAM2~\cite{ravi2024sam2,ren2024groundedsam}, SAM3~\cite{carion2025sam3}, COSINE~\cite{liu2025cosine}, Mask-Adapter~\cite{li2025maskadapter}, MedSAM~\cite{ma2024medsam}, and BiomedParse~\cite{zhao2025biomedparse}---preserve structured predictions or medical prompts, while LISA~\cite{lai2024lisa} targets single-mask LLM reasoning. However, conditioning decoders with entangled text embeddings causes acute collapse under unseen clinical phrasing. \method{} works cleanly across frozen Qwen2.5-7B~\cite{yang2024qwen25}, CLIP~\cite{radford2021clip}, and MedSigLIP~\cite{zhai2023siglip,sellergren2025medsiglip} encoders by explicitly factorizing prompts into supervised cell, tissue, and relation slots for FiLM proposal modulation~\cite{perez2018film} and layer-wise decoding.

\section{Methodology}
\label{sec:method}

\subsection{Problem Formulation and Overview}
\label{sec:method_overview}

Given an H\&E histopathology ROI $\mathbf{I} \in \mathbb{R}^{3 \times H \times W}$ ($H\!=\!W\!=\!1024$) and a natural-language prompt $\phi$, our model predicts the exact set of query-matched nucleus instances $\mathcal{Y} = \{(\hat{m}_k, \hat{b}_k, \hat{c}_k, \hat{s}_k)\}_{k=1}^{N}$, where $\hat{m}_k \in \{0,1\}^{H\times W}$ is the binary mask, $\hat{b}_k \in [0,1]^4$ is the normalized box, $\hat{c}_k \in \{1,\dots,C_{\text{nuc}}\}$ is the nucleus category, $\hat{s}_k \in [0,1]$ is the confidence score, and $N \ge 0$ is the prompt-dependent instance count ($N\!=\!0$ for negative queries). No tissue map or Oracle rule filter is available at inference.

\begin{figure*}[t]
  \centering
  \includegraphics[width=0.95\textwidth]{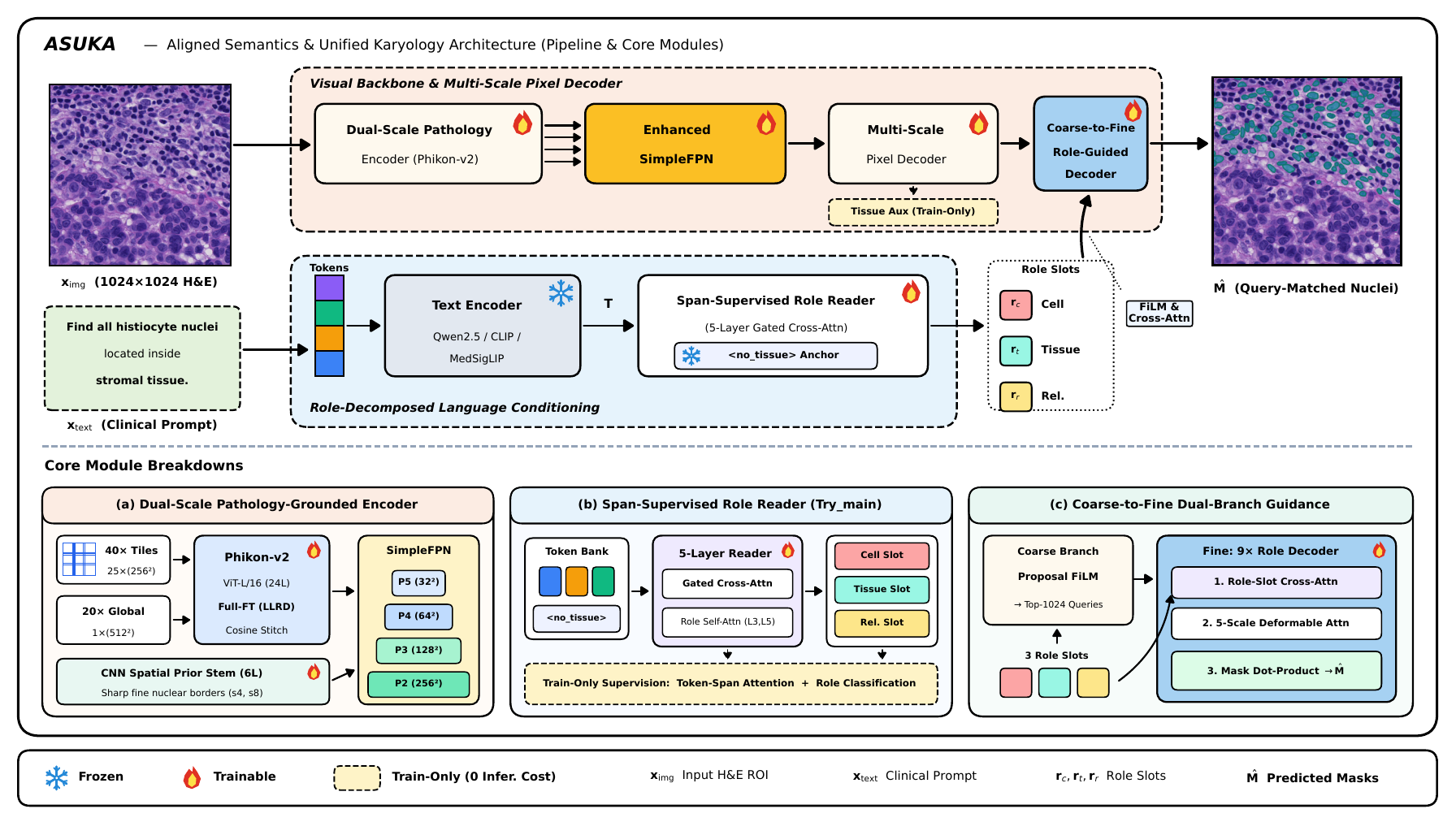}
  \caption{\textbf{Architecture of \method.} \emph{Top:} End-to-end workflow taking an H\&E ROI $\mathbf{x}_{\text{img}}$ and clinical prompt $\mathbf{x}_{\text{text}}$ to directly predict query-matched nucleus masks $\hat{\mathbf{M}}$ without any test-time tissue map. \emph{Bottom:} Zoomed breakdowns of the three core modules: \emph{(a)} Dual-Scale Pathology-Grounded Encoder ($40\times$ overlapping tiles + $20\times$ global view through full-FT Phikon-v2, paired with a stride-4/8 CNN spatial stem and SimpleFPN); \emph{(b)} Span-Supervised Role Reader (\texttt{Try\_main}) with frozen \texttt{<no\_tissue>} anchor extracting explicit Cell ($\mathbf{r}_c$), Tissue ($\mathbf{r}_t$), and Relation ($\mathbf{r}_r$) slots; and \emph{(c)} Coarse-to-Fine Dual-Branch Semantic Guidance combining coarse regional Proposal FiLM with a fine 9-layer Role-Guided Decoder. Snowflake and flame icons denote frozen and trainable modules; dashed amber boxes denote training-only supervision with zero inference cost.}
  \label{fig:pipeline}
\end{figure*}

Figure~\ref{fig:pipeline} depicts our four-stage architecture: (1) a \emph{Dual-Scale Pathology-Grounded Visual Encoder} resolving the cytological--architectural granularity trade-off; (2) a \emph{Multi-Scale Pixel Decoder} with a training-only decoupled compartment head; (3) a \emph{Span-Supervised Role-Decomposed Text Reader}; and (4) \emph{Coarse-to-Fine Dual-Branch Semantic Guidance} coupling memory-level regional FiLM alignment (coarse branch) with iterative per-query role cross-attention decoding (fine branch). Every variable in the core equations below is defined explicitly where introduced.

\subsection{Dual-Scale Pathology-Grounded Visual Representation Learning}
\label{sec:method_backbone}

\paragraph{Representation Bottleneck of Generic Hierarchical Encoders.}
Conventional query-based instance segmenters such as MaskDINO~\cite{li2023maskdino} pair their multi-scale decoder with a COCO-pretrained Swin-L backbone~\cite{liu2021swin} (234M total parameters). Empirical probing reveals three structural failure modes of generic natural-image encoders on dense pathology queries:
(1)~\emph{Domain-shift saturation:} halving capacity from Swin-L to Swin-B leaves unseen PUMA accuracy unchanged ($39.65\%$ vs.\ $39.59\%$ qF1@0.5), proving that COCO features lack cytomorphological priors for chromatin and cytoplasm rather than model size;
(2)~\emph{Fine-grained cell confusion and tissue blindness:} wrong-cell-class errors in the right tissue cause $51.9\%$ of seen false positives, while linear readout on Swin-L's stride-16 map yields only $35.1\%$ 5-class tissue mIoU---misclassifying $82.7\%$ of epidermis as tumor and scoring $0.0\%$ on necrosis;
(3)~\emph{Small-ROI overfitting:} on compact pathology cohorts (139 PUMA training ROIs), natural-image filters memorize slide staining rather than generalizable cellular prototypes.

Replacing Swin-L with \textbf{Phikon-v2} (a 24-layer ViT-L/16 pretrained via DINOv2 on histology)~\cite{filiot2024phikonv2} directly resolves domain mismatch. Yet naively applying a plain ViT-L/16 to $1024\times1024$ ROIs fails in three ways: full-image positional interpolation distorts geometry, narrow tiles lack macro-tissue context, and $16\times16$ patches blur $10\text{--}25$\,px nuclear contours. Our drop-in \texttt{PhikonV2FullFTBackbone} solves all three via three parallel streams.

\paragraph{Stream 1: $40\times$ Overlapping Tiled Phikon-v2 with Raised-Cosine Stitching.}
We partition $\mathbf{I}$ into a $5\times5$ grid of $M\!=\!25$ overlapping $256\times256$ tiles with stride $192$\,px ($t_p\!=\!16$ patches per tile side on a $g\times g\!=\!64\times64$ full-ROI grid). Phikon-v2 extracts tile grids $\mathbf{U}_{\ell,m} \in \mathbb{R}^{1024\times t_p\times t_p}$ at three depths $\ell \in \{12, 18, 24\}$ (Layer~12 for fine nuclear texture, Layer~18 for mid-level morphology, Layer~24 + LayerNorm for deep semantics). To assemble a seamless full-ROI map $\mathbf{F}_\ell \in \mathbb{R}^{1024\times g\times g}$ while keeping gradients differentiable across all 24 layers, we blend overlapping tiles via a 2D raised-cosine window $\mathbf{W} \in \mathbb{R}^{t_p\times t_p}$ with $W_{u,v}\!=\!(\sin^2(\pi(u\!+\!0.5)/t_p)\!+\!0.05)(\sin^2(\pi(v\!+\!0.5)/t_p)\!+\!0.05)$:
\begin{equation}
  \mathbf{F}_\ell(y,x) = \frac{\sum_{m \in \mathcal{N}(y,x)} W_{\Delta y_m, \Delta x_m}\,\mathbf{U}_{\ell,m}(\Delta y_m, \Delta x_m)}{\sum_{m \in \mathcal{N}(y,x)} W_{\Delta y_m, \Delta x_m} + \varepsilon},
  \label{eq:stitch}
\end{equation}
where $(y,x)$ is a patch coordinate on the $64\times64$ grid, $(\Delta y_m, \Delta x_m)\!=\!(y\!-\!y_m, x\!-\!x_m)$ is the local coordinate relative to tile $m$'s top-left patch offset $(y_m,x_m)$, $\mathcal{N}(y,x)$ is the set of tiles covering $(y,x)$, and $\varepsilon\!=\!10^{-6}$ prevents zero division.

\paragraph{Stream 2 ($20\times$ Global View) and Stream 3 (CNN Spatial Prior Stem).}
To capture mesoscale tissue architecture (e.g., epidermal layers and vessel walls) missed by $256^2$ tiles, Stream~2 downsamples $\mathbf{I}$ bilinearly to $512\times512$ and runs one shared Phikon-v2 pass, producing global feature map $\mathbf{G}_{24} \in \mathbb{R}^{1024\times32\times32}$. Conversely, to recover fine nuclear borders and cytoplasmic pigment finer than ViT's stride-16 patch grid, Stream~3 applies a lightweight 6-layer Conv--GroupNorm--GELU \texttt{SpatialPriorStem} ($2.47\text{M}$ params) to $\mathbf{I}$, yielding high-resolution spatial priors $\mathbf{S}_4 \in \mathbb{R}^{192\times256\times256}$ (stride~4) and $\mathbf{S}_8 \in \mathbb{R}^{384\times128\times128}$ (stride~8). The CNN deliberately stops at stride~8 because Phikon-v2 already covers strides~16 ($\mathbf{F}_{24}$) and~32 ($\mathbf{G}_{24}$), avoiding redundant low-resolution parameters.

\paragraph{Enhanced Lean SimpleFPN and Full-Parameter LLRD Adaptation.}
A lightweight depthwise-separable \texttt{SimpleFPN} ($\sim\!5.8\text{M}$ params) fuses all three streams into Swin-L-compatible scales $\{\mathbf{P}_2,\mathbf{P}_3,\mathbf{P}_4,\mathbf{P}_5\}$ (channels $\{192,384,768,1536\}$, strides $\{4,8,16,32\}$) for drop-in compatibility with MaskDINO's pretrained pixel decoder:
\begin{equation}
  \begin{aligned}
    \mathbf{P}_2 &= \mathbf{S}_4 + \mathrm{Up}_4\!\big(\phi^{\text{zero}}_{12}(\mathbf{F}_{12})\big), \\
    \mathbf{P}_3 &= \psi_3\!\Big(\mathbf{S}_8 + \mathrm{Up}_2\!\big(\phi_{18}(\mathbf{F}_{18})\big) + \mathrm{Up}_2\!\big(\phi^{\text{zero}}_{24}(\mathbf{F}_{24})\big)\Big), \\
    \mathbf{P}_4 &= \psi_4\!\big([\mathbf{F}_{24};\; \mathrm{Up}_2(\mathbf{G}_{24})]\big), \quad \mathbf{P}_5 = \psi_5(\mathbf{P}_4) + \phi^{\text{zero}}_{g}(\mathbf{G}_{24}),
  \end{aligned}
  \label{eq:fpn}
\end{equation}
where $\mathrm{Up}_k(\cdot)$ is $k\times$ bilinear upsampling, $[\cdot;\cdot]$ is channel concatenation, $\phi^{\text{zero}}_{(\cdot)}$ are zero-initialized $1\times1$ projections (stabilizing step-0 gradients), $\phi_{18}$ is a GroupNorm--Conv1$\times$1--GELU layer, and $\psi_3,\psi_4,\psi_5$ are depthwise-separable fusion/downsampling blocks. Injecting $\mathbf{F}_{24}$ directly into $\mathbf{P}_3$ ($128^2$) enriches the core nucleus-detection scale with top-level semantics, while skipping native $32^2$ $\mathbf{G}_{24}$ directly into $\mathbf{P}_5$ avoids round-trip resampling loss. Rather than keeping the foundation backbone frozen or adapting only its upper layers~\cite{hu2022lora}---which under-adapts mid-level cellular morphology---we fine-tune all 24 Phikon-v2 blocks using Layer-Wise Learning-Rate Decay (LLRD: top multiplier $0.2$, decay $0.90$), linear stochastic depth ($\text{DropPath}\;0\!\to\!0.05$), and a 500-iteration warm-up freeze of Phikon-v2 while the CNN stem and SimpleFPN initialize.

\begin{figure*}[t]
  \centering
  \includegraphics[width=0.95\textwidth]{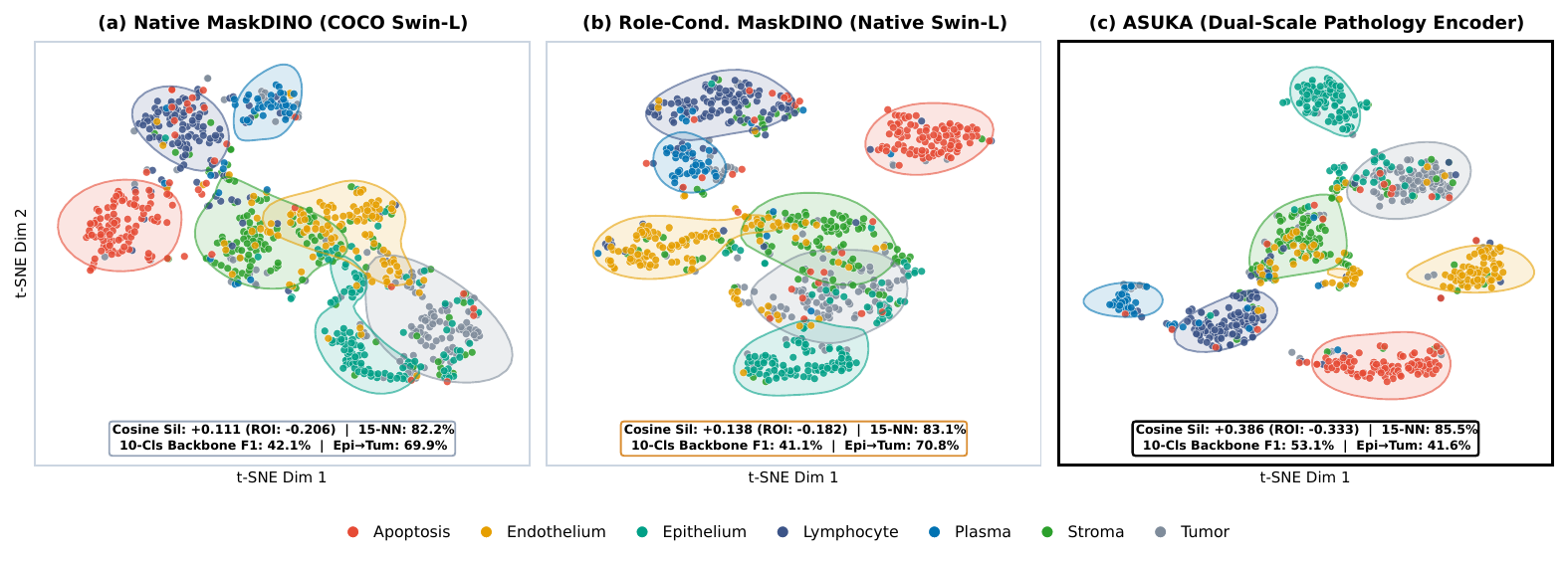}
  \caption{\textbf{Leak-free Cosine 2D t-SNE manifold of pure visual-encoder features across the 7 major diagnostic melanoma nuclear lineages on 765 unseen PUMA validation nuclei (20 Val ROIs, up to 120/class; multi-scale backbone $\mathbf{P}_3\text{--}\mathbf{P}_5$ projected via a frozen 6D linear discriminant subspace fitted strictly on the 139 Train ROIs; shaded contours mark KDE density cores; zero Val leakage).} \emph{(a)} Native MaskDINO (COCO Swin-L) entangles epithelium with tumor and stroma with endothelium (Cosine Sil $+0.111$, ROI $-0.206$, $15$-NN $82.2\%$, 10-cls Backbone F1 $42.1\%$, Epi$\to$Tum $69.9\%$). \emph{(b)} Role conditioning on native Swin-L leaves stroma--tumor overlap and Epi$\to$Tum ($70.8\%$) unresolved (Cosine Sil $+0.138$). \emph{(c)} \method{}'s dual-scale pathology encoder separates all seven diagnostic lineages into non-overlapping, compact islands (\textbf{$3.5\times$ higher Cosine Sil $+0.386$}, ROI $-0.333$, $15$-NN $85.5\%$, 10-cls Backbone F1 $53.1\%$, Epi$\to$Tum $41.6\%$).}
  \label{fig:feat_dist}
\end{figure*}

\paragraph{Feature Distribution Analysis: Generic Hierarchical Encoder vs.\ \method.}
Figure~\ref{fig:feat_dist} provides direct, leak-free 2D Cosine t-SNE evidence on the identical $765$ stratified nuclei (up to $120$/class across the seven major diagnostic melanoma lineages representing $>90\%$ of validation nuclei) from the $20$ unseen PUMA validation ROIs, comparing pure multi-scale visual-encoder features ($\mathbf{P}_3\text{--}\mathbf{P}_5$, $2{,}688$-dim) projected through a frozen 6D linear discriminant subspace fitted strictly on the $139$ training ROIs (zero validation label access) and L2-normalized onto the unit hypersphere. Removing slide-staining nuisance drives ROI Silhouette deeply negative ($-0.333$ for \method; even in raw unsupervised PCA-50 backbone space, \method{} slashes slide-stain ROI Silhouette from $+0.211$ under Swin-L down to $+0.012$), isolating true cytological separability. Under native COCO-pretrained Swin-L (Figure~\ref{fig:feat_dist}a), core contours physically collide across clinically critical pairs---epithelium directly overlaps tumor ($69.9\%$ Epi$\to$Tum) and stroma entangles with endothelium (Cosine Cell Silhouette $+0.111$, $82.2\%$ $15$-NN, $42.1\%$ 10-class Backbone Macro-F1). Adding role-based language conditioning while retaining native Swin-L (Figure~\ref{fig:feat_dist}b) barely shifts visual geometry (Cosine Sil $+0.138$) and leaves stroma--tumor collision, 10-class Backbone Macro-F1 ($41.1\%$), and Epi$\to$Tum ($70.8\%$) unresolved---proving semantic conditioning alone cannot compensate for a natural-image visual bottleneck. In stark contrast, \method{}'s full-FT dual-scale pathology encoder (Figure~\ref{fig:feat_dist}c) cleanly partitions all seven diagnostic lineages into \emph{zero-overlap}, compact islands separated by wide inter-class margins: (i)~benign epithelium detaches completely at the top away from tumor (cutting Epi$\to$Tum by $-28.3$\,pp to $41.6\%$); (ii)~plasma cells (far left), endothelium (far right), lymphocytes, stroma, and apoptotic bodies form tight, isolated modes, lifting Cosine Cell Silhouette \textbf{$3.5\times$} to \textbf{$+0.386$} (and \textbf{$4.2\times$} across all 10 classes: $+0.064\!\to\!+0.270$), $15$-NN consistency to \textbf{$85.5\%$}, and full 10-class Backbone Macro-F1 to \textbf{$53.1\%$} ($+11.0$\,pp over Native MaskDINO); and (iii)~an aligned t-SNE audit on PanopTILs breast cancer nuclei follows the identical protocol.

\subsection{Decoupled Auxiliary Tissue Supervision}
\label{sec:method_aux}

Supervising the detector solely via sparse query-matched nuclei yields weak tissue-boundary gradients, causing spatial rule violations (right cell in wrong tissue). Yet attaching a dense tissue loss directly to backbone $\mathbf{P}_4$ causes region-smoothing gradients that blur isolated rare nuclei. We resolve this tension cleanly by attaching a lightweight 2-layer dilated convolutional \texttt{TissueAuxHead} (training-only) \textbf{strictly to pixel-decoder scale $\mathbf{M}_2 \in \mathbb{R}^{256\times64\times64}$} among the five multi-scale outputs $\{\mathbf{M}_0,\dots,\mathbf{M}_4\}$ of \texttt{MaskDINOEncoder}. Let $\mathbf{Z}_{\text{tis}} \in \mathbb{R}^{C_{\text{tis}}\times64\times64}$ denote predicted tissue logits ($C_{\text{tis}}\!=\!5$ on PUMA, $4$ on PanopTILs), $\mathbf{Y}_{\text{tis}}$ the downsampled training-only tissue ground truth (background/white ignored as $255$), and $\mathbf{w}_{\text{tis}}$ clamped inverse-square-root class weights ($\max/\min \le 3.0$). The auxiliary loss is:
\begin{equation}
  \begin{aligned}
    \mathcal{L}_{\text{tis}} &= (1\!-\!\eta_{\text{dice}})\,\mathcal{L}_{\text{CE}}(\mathbf{Z}_{\text{tis}}, \mathbf{Y}_{\text{tis}};\, \mathbf{w}_{\text{tis}}) \\
    &\quad + \eta_{\text{dice}}\,\mathcal{L}_{\text{SoftDice}}(\mathbf{Z}_{\text{tis}}, \mathbf{Y}_{\text{tis}}),
  \end{aligned}
  \label{eq:aux_tis}
\end{equation}
where $\eta_{\text{dice}}\!=\!0.5$ balances weighted cross-entropy $\mathcal{L}_{\text{CE}}$ and major-class Soft Dice $\mathcal{L}_{\text{SoftDice}}$. Because \texttt{TissueAuxHead} is disabled at test time, it incurs \textbf{0.0 FLOPs and 0.0\,ms inference overhead} with zero test-time tissue masks.

\subsection{Span-Supervised Role-Decomposed Text Reader and Role-Guided Decoding}
\label{sec:method_text}

\paragraph{Why Factorize Prompts into Explicit Role Slots?}
Every spatial pathology query combines three orthogonal factors: target \emph{cell} (or group), \emph{tissue} compartment, and spatial \emph{relation} (\emph{none}/\emph{include}/\emph{exclude}). Feeding entangled sentence vectors or unconstrained token pools into MaskDINO causes template memorization, relation polarity reversals under contrastive exclusion clauses, and spurious tissue hallucinations on pure-cell queries.

\paragraph{Gated Multi-Head Role Reader (\texttt{Try\_main}) with Frozen \texttt{<no\_tissue>} Anchor.}
Given frozen text-encoder token embeddings $\mathbf{T} \in \mathbb{R}^{L \times D_t}$ (valid length $L$, dimension $D_t$), dropout-regularized linear layers ($p\!=\!0.15$) project them to $D\!=\!256$ keys $\mathbf{K} \in \mathbb{R}^{L\times D}$ and normalized values $\mathbf{V} \in \mathbb{R}^{L\times D}$. To cleanly handle unconstrained queries without forcing attention onto unrelated words, we append a frozen pre-encoded \texttt{<no\_tissue>} anchor $\mathbf{a}_\varnothing \in \mathbb{R}^{D_t}$ (projected via the same key layer into $\mathbf{k}_\varnothing$ with zero value vector) to form $\tilde{\mathbf{K}} \!=\! \mathrm{LN}([\mathbf{K};\,\mathbf{k}_\varnothing]) \in \mathbb{R}^{(L+1)\times D}$; only the tissue and relation slots may attend to position $L\!+\!1$. Four learnable role queries $\mathbf{Q}^{(0)} \in \mathbb{R}^{4\times D}$ (Cell, Tissue, Relation, Context) read $(\tilde{\mathbf{K}}, \mathbf{V})$ over $T\!=\!5$ layers (with residual 4-head inter-role self-attention at layers $3$ and $5$). At layer $t \in \{1,\dots,5\}$, a learned sigmoid gate $\mathbf{g}_t \in (0,1)^D$ blends static role identity $\mathbf{Q}_{\text{id}}$ with evolving state $\mathbf{R}^{(t-1)}$, updating slots via $H_r\!=\!4$-head attention ($d_h\!=\!64$):
\begin{equation}
  \begin{aligned}
    \tilde{\mathbf{Q}}^{(t)} &= \mathrm{LN}\!\Big((1\!-\!\mathbf{g}_t)\odot \mathbf{Q}_{\text{id}} + \mathbf{g}_t \odot \mathbf{W}_{q}^{(t)}\mathrm{LN}(\mathbf{R}^{(t-1)})\Big), \\
    \mathbf{A}^{(t)} &= \mathrm{softmax}\!\left(\frac{\tilde{\mathbf{Q}}^{(t)}\tilde{\mathbf{K}}^{\top}}{\sqrt{d_h}} + \mathbf{B}_{\text{rel}}\right), \\
    \mathbf{R}^{(t)} &= \mathrm{LN}\!\Big(\mathbf{R}^{(t-1)} + \beta_t\, \mathbf{W}_o\big(\mathbf{A}^{(t)}_{:,1:L}\mathbf{V}\big)\Big),
  \end{aligned}
  \label{eq:role_read}
\end{equation}
where $\odot$ is element-wise multiplication, $\mathbf{W}_q^{(t)}$ and $\mathbf{W}_o$ are linear projections, $\beta_t$ is a learnable step scale, $\mathbf{B}_{\text{rel}}$ adds a learned scalar bias solely to the relation slot's null-anchor logit, and $\mathbf{A}^{(t)}_{:,1:L}$ restricts value readout to the $L$ real tokens so attending to $L\!+\!1$ cleanly zeroes out absent tissue/relation slots.

We supervise the three semantic slots $\mathbf{R}_{\text{sup}}\!=\![\mathbf{r}_c,\mathbf{r}_t,\mathbf{r}_r]\!=\!\mathbf{R}^{(5)}_{1:3}$ using weighted token-span attention alignment ($0.2$ on layer~1 + $0.8$ on layer~5, role weights $1.0 / 1.0 / 0.5$) plus discrete role classification:
\begin{equation}
  \mathcal{L}_{\text{role}} = \mathcal{L}_{\text{span}}(\bar{\mathbf{A}}^{(1)}, \bar{\mathbf{A}}^{(5)}, \mathbf{S}_{\text{span}}) + \frac{1}{3}\sum_{i=1}^{3}\mathcal{L}_{\text{CE}}(\mathbf{W}_{\text{cls}}^{(i)}\mathbf{r}_i, y_i^{\text{role}}),
  \label{eq:role_loss}
\end{equation}
where $\bar{\mathbf{A}}^{(t)}$ is the head-averaged attention map, $\mathbf{S}_{\text{span}}$ denotes ground-truth role-span indices (or null anchor $L\!+\!1$), and $\mathbf{W}_{\text{cls}}^{(i)}, y_i^{\text{role}}$ are the linear head and label for role $i \in \{c,t,r\}$. Only $\mathbf{R}_{\text{sup}}$ enters the visual decoder (omitting the unsupervised context slot prevents attention hijacking).

\paragraph{Coarse- and Fine-Grained Dual-Branch Semantic Guidance and Training Objective.}
We inject the factorized role slots $\mathbf{R}_{\text{sup}}\!=\![\mathbf{r}_c,\mathbf{r}_t,\mathbf{r}_r]$ into MaskDINO along two complementary semantic granularities. In the \emph{coarse-grained regional branch}, prior to two-stage Top-$K$ proposal selection ($K\!=\!1024$), concatenated slots $[\mathbf{r}_c;\,\mathbf{r}_t;\,\mathbf{r}_r] \in \mathbb{R}^{3D}$ pass through a 2-layer MLP predicting global FiLM parameters $(\boldsymbol{\gamma}, \boldsymbol{\beta}) \in \mathbb{R}^D \times \mathbb{R}^D$ that modulate the flattened multi-scale pixel-decoder memory $\mathbf{E} \in \mathbb{R}^{S\times D}$ across tissue compartments and composite lineages:
\begin{equation}
  \hat{\mathbf{E}} = \mathbf{E} + \alpha_{\text{film}}\big(\tanh(\boldsymbol{\gamma}) \odot \mathrm{LN}(\mathbf{E}) + \boldsymbol{\beta}\big),
  \label{eq:film}
\end{equation}
where $S$ is the multi-scale spatial token count and $\alpha_{\text{film}}$ is a learnable residual gate (init $0.1$). In the \emph{fine-grained instance branch}, the selected Top-$K$ proposals undergo an initial role fusion and 9 layers of \texttt{MaskDINODecoder} refinement, each applying residual per-query cross-attention to the individual slots $\mathbf{R}_{\text{sup}}$ before 5-scale deformable visual attention and dot-product mask decoding with $\mathbf{M}_{\text{mask}}$---resolving fine cytological boundaries and spatial inclusion/exclusion rules at the individual-nucleus level. End-to-end training minimizes:
\begin{equation}
  \mathcal{L}_{\text{total}} = \sum_{s\in\Omega}\omega_s\,\mathcal{L}_{\text{set}}^{(s)} + \mathcal{L}_{\text{dn}} + \lambda_{\text{role}}\,\mathcal{L}_{\text{role}} + \lambda_{\text{tis}}\,\mathcal{L}_{\text{tis}},
  \label{eq:total_loss}
\end{equation}
where $\omega_s$ decays linearly ($1.0\!\to\!0.3$) across supervised decoder stages $\Omega$, $\mathcal{L}_{\text{dn}}$ is capped 100-query denoising loss, $\lambda_{\text{role}}\!=\!0.1$, and $\lambda_{\text{tis}}\!=\!0.2$. Inside $\mathcal{L}_{\text{set}}^{(s)}$, calibrated Focal loss ($\alpha\!=\!0.22, \gamma\!=\!1.75$) pairs with \emph{Empty-GT Classification Normalization} ($N_{\text{ref}}\!=\!100$ denominator on $N_{\text{gt}}\!=\!0$ negative queries), preventing negative gradients from overwhelming dense positive recall.

\section{Benchmarks and Abstract Prompt Protocol}
\label{sec:dataset}

\subsection{Histopathology Datasets}
\label{sec:datasets_overview}

We evaluate \method{} on two complementary histopathology benchmarks pairing dense nuclear instance annotations with regional tissue masks across distinct cancer types and cellular densities (Table~\ref{tab:dataset_summary}):
\textbf{PUMA (Melanoma)~\cite{schuiveling2025puma}} comprises $1024\times1024$ $40\times$ ($0.25$\,MPP) H\&E ROIs partitioned with strict image-stem isolation ($139$ train / $20$ val / $40$ test), covering $10$ nucleus categories, $1$ composite clinical group (\emph{immune nuclei}: lymphocyte, neutrophil, plasma cell), $5$ tissue compartments (\emph{tumor}, \emph{stroma}, \emph{epidermis}, \emph{necrosis}, \emph{blood vessel}), $27$ active main rules ($11$ none / $10$ include / $6$ exclude), and $4$ held-out unseen composition rules.
\textbf{PanopTILs (TCGA-BRCA Breast Cancer)~\cite{liu2024panoptils}} comprises $1{,}709$ $1024\times1024$ ($0.25$\,MPP) ROIs partitioned with strict patient and slide isolation ($1{,}093$ train / $275$ val / $341$ test across $97 / 24 / 30$ patients), spanning $8$ nucleus classes, $3$ clinical groups (\emph{all TILs}, \emph{all stromal}, \emph{all active cells}), $4$ core tissue compartments (\emph{tumor}, \emph{stroma}, \emph{dense TIL infiltrate}, \emph{necrosis/debris}), $30$ main rules ($11 / 10 / 9$), and $4$ held-out composition rules, reaching up to $1{,}402$ nuclei per ROI.

\begin{table}[t]
  \centering
  \caption{\textbf{Summary of the PUMA and PanopTILs spatial nuclei query protocols.} Both enforce split isolation, tri-role structuring, 12-base clinical syntax, and disjoint seen/unseen vocabularies.}
  \label{tab:dataset_summary}
  \setlength{\tabcolsep}{3.5pt}
  \renewcommand{\arraystretch}{1.04}
  \scriptsize
  \resizebox{\linewidth}{!}{%
  \begin{tabular}{@{}lcc@{}}
    \toprule
    \textbf{Protocol Attribute} & \textbf{PUMA (Melanoma)} & \textbf{PanopTILs (Breast)} \\
    \midrule
    ROI Resolution / Scale & $1024^2$ ($0.25$\,MPP) & $1024^2$ ($0.25$\,MPP) \\
    Train / Val / Test ROIs & $139$ / $20$ / $40$ & $1{,}093$ / $275$ / $341$ \\
    Split Isolation Criterion & Image-stem disjoint & Patient \& slide disjoint \\
    Nucleus Classes (+ Groups) & $10$ (+ $1$ immune) & $8$ (+ $3$ clinical) \\
    Core Tissue Compartments & $5$ compartments & $4$ compartments \\
    Main Rules ($r$: none/inc/exc) & $27$ ($11 / 10 / 6$) & $30$ ($11 / 10 / 9$) \\
    Held-Out Composition Rules & $4$ unseen tuples & $4$ unseen tuples \\
    Training Prompt Bank & $972$ ($27\!\times\!12\!\times\!3$) & $1{,}080$ ($30\!\times\!12\!\times\!3$) \\
    Positive / Negative Query Ratio & $83.1\%$ / $16.9\%$ & $\sim\!80\text{--}83\%$ / $17\text{--}20\%$ \\
    Paired Seen / Unseen Test Set & $528$ / $528$ queries & Paired ($\sim\!600\text{--}750$) \\
    Max Nuclei per ROI / $K$ & $913$ / $K\!=\!1024$ & $1{,}402$ / $K\!=\!1024$ \\
    Eval.\ Min.\ Area Policy & $\ge 140$\,px & $\ge 1$\,px (small TILs) \\
    \bottomrule
  \end{tabular}}
\end{table}

\subsection{Abstract Prompt Design and Unseen Evaluation Protocol}
\label{sec:prompt_protocol}

Rather than listing concrete surface templates, we formalize the \textbf{abstract generative protocol} shared by both benchmarks along four principles:

\paragraph{1. Tri-Role Tuple Schema and Span Invariants.}
Each query realizes an abstract tuple $(c, t, r)$ over cell entity/group $c$, tissue compartment $t \in \mathcal{T} \cup \{\varnothing\}$, and spatial operator $r \in \{\text{none}, \text{include}, \text{exclude}\}$ evaluated against each nucleus's pixel-overlap primary tissue label. Training prompts carry character-aligned role spans $(\langle\mathrm{C}\rangle, \langle\mathrm{T}\rangle, \langle\mathrm{R}\rangle)$ projected to each text encoder's subword tokens under two strict invariants: (i) unconstrained queries ($r\!=\!\text{none}$) have strictly zero $\langle\mathrm{T}\rangle/\langle\mathrm{R}\rangle$ spans even when tissue-agnostic phrasing is present, training attention to lock onto $\mathbf{a}_\varnothing$; and (ii) in two-step exclusion prompts, $\langle\mathrm{R}\rangle$ marks solely the exclusion operator rather than downstream spatial prepositions.

\paragraph{2. Multi-Base Clinical Syntactic Diversity.}
Each rule is instantiated across $12$ orthogonal clinical syntactic bases ($\text{Base}_0\text{--}\text{Base}_{11}$) $\times$ $3$ lexical variants ($36$ phrasings/rule; median $14$ words, $p_{90}\!=\!21$, zero truncation across Qwen, CLIP, and MedSigLIP). $\text{Base}_0\text{--}\text{Base}_2$ encode concise canonical directives (matching Seen test style), while $\text{Base}_3\text{--}\text{Base}_{11}$ reflect authentic pathology SOP discourse: long unconstrained full-field quantification directives (breaking short-sentence shortcuts for $r\!=\!\text{none}$), compartment-fronted and two-step focus clauses with primary-tissue disambiguation ($r\!=\!\text{include}$), and direct, fronted, and two-step sequential exclusion clauses ($r\!=\!\text{exclude}$), strictly avoiding non-clinical conversational wrappers.

\paragraph{3. Disjoint Vocabulary Firewall and Unseen Stress Regimes.}
Action verbs, field-of-view descriptors, cytological synonyms, and tissue synonyms are partitioned beforehand into strictly disjoint \emph{seen} and \emph{held-out unseen} lexicons (zero inflectional leakage and zero sentence overlap). Evaluation pairs every Seen query 1-to-1 with an Unseen paraphrase on the identical ROI, rule, and target set across three balanced diagnostic axes: \textbf{Lexical Substitution} (held-out synonyms, canonical syntax), \textbf{Syntactic Order Inversion} (fronted/inverted clauses), and \textbf{Free-Form Clinical Paraphrasing (\texttt{Hard Free})} (simultaneous lexical, structural, and implicit-exclusion shifts).

\paragraph{4. Structured Hard-Negative Queries.}
Approximately $17\text{--}20\%$ of queries are empty-target negatives ($N_{\text{gt}}\!=\!0$) distributed across three regimes---\emph{cell-absent} (target cell missing), \emph{include-mismatch} (cell present only outside the requested tissue), and \emph{exclude-exhausted} (all instances reside inside the excluded tissue)---rigorously testing joint cytological and spatial grounding.

\section{Experiments}
\label{sec:experiments}

\subsection{Experimental Setup, Baselines, and Metrics}
\label{sec:exp_setup}

\begin{table*}[t]
  \centering
  \caption{\textbf{Main quantitative comparison on PUMA (528 strictly paired Seen and Unseen queries).} Privileged Oracle methods use ground-truth tissue maps at test time; all direct language models and \method{} receive only the H\&E ROI and text prompt. \best{Bold} and \second{underline} mark best and second-best non-privileged results per column. \ph{} indicates metric not applicable to that method family.}
  \label{tab:puma_main}
  \setlength{\tabcolsep}{2.9pt}
  \renewcommand{\arraystretch}{0.98}
  \scriptsize
  \resizebox{\textwidth}{!}{%
  \begin{tabular}{@{}ll|ccccccc|ccccccc@{}}
    \toprule
    & & \multicolumn{7}{c|}{\textbf{Seen Reference Prompts (528 Queries)}} & \multicolumn{7}{c}{\textbf{Unseen Paraphrased Prompts (528 Paired Queries)}} \\
    \cmidrule(lr){3-9} \cmidrule(lr){10-16}
    \textbf{Grp} & \textbf{Method (Backbone / Text)} & \textbf{qPQ}$\uparrow$ & \textbf{qF1}$\uparrow$ & \textbf{qAP50}$\uparrow$ & \textbf{RVR}$\downarrow$ & \textbf{N-Acc}$\uparrow$ & \textbf{NegFP}$\downarrow$ & \textbf{MAE}$\downarrow$ & \textbf{qPQ}$\uparrow$ & \textbf{qF1}$\uparrow$ & \textbf{qAP50}$\uparrow$ & \textbf{RVR}$\downarrow$ & \textbf{N-Acc}$\uparrow$ & \textbf{NegFP}$\downarrow$ & \textbf{MAE}$\downarrow$ \\
    \midrule
    \rowcolor{oracletint}
    & MaskDINO + GT Oracle (Swin-L) & 0.4498 & 0.4850 & 0.5607 & 0.0828 & 0.6038 & 16.42 & 20.12 & 0.4498 & 0.4850 & 0.5607 & 0.0828 & 0.6038 & 16.42 & 20.12 \\
    \rowcolor{oracletint}
    \multirow{-2}{*}{\rotatebox[origin=c]{90}{\tiny Oracle}}
    & HoVer-Net + GT Oracle (R50) & 0.4222 & 0.3845 & \ph & 0.0518 & 0.7830 & 21.50 & 25.07 & 0.4222 & 0.3845 & \ph & 0.0518 & 0.7830 & 21.50 & 25.07 \\
    \rowcolor{oracletint}
    & CellViT + GT Oracle (ViT-256) & 0.4031 & 0.3869 & \ph & 0.0706 & 0.7075 & 17.98 & 24.86 & 0.4031 & 0.3869 & \ph & 0.0706 & 0.7075 & 17.98 & 24.86 \\
    \midrule
    & Native MaskDINO (Class-Only) & 0.3023 & 0.4180 & 0.4674 & 0.3424 & 0.0943 & 61.59 & 50.37 & 0.3023 & 0.4180 & 0.4674 & 0.3424 & 0.0943 & 61.59 & 50.37 \\
    \multirow{-2}{*}{\rotatebox[origin=c]{90}{\tiny Cls}}
    & HoVer-Net (Class-Only) & 0.3115 & 0.3341 & \ph & 0.2960 & 0.4057 & 60.16 & 50.74 & 0.3115 & 0.3341 & \ph & 0.2960 & 0.4057 & 60.16 & 50.74 \\
    & CellViT (Class-Only) & 0.2895 & 0.3254 & \ph & 0.3335 & 0.3491 & 55.21 & 47.53 & 0.2895 & 0.3254 & \ph & 0.3335 & 0.3491 & 55.21 & 47.53 \\
    \midrule
    & COSINE (ConvNeXt / CLIP) & 0.1439 & 0.0000 & 0.0000 & \ph & 0.7170 & 177.9 & 300.9 & 0.1439 & 0.0000 & 0.0000 & \ph & 0.7170 & 169.8 & 263.8 \\
    & Mask-Adapter (ConvNeXt / CLIP) & 0.1780 & 0.0000 & 0.0000 & \ph & \best{0.8868} & 11.92 & 71.24 & 0.1894 & 0.0000 & 0.0000 & \ph & \best{0.9434} & \best{2.98} & 68.74 \\
    & Grounded-SAM2 (Swin-T+SAM2) & 0.1929 & 0.1772 & 0.2705 & \ph & 0.3679 & 41.03 & 225.0 & 0.1550 & 0.1236 & 0.1927 & \ph & 0.3585 & 47.99 & 168.9 \\
    & SAM3 (ViT-H / Text) & 0.2423 & 0.2795 & 0.5512 & 0.2957 & 0.2736 & 95.01 & 167.2 & 0.1894 & 0.1617 & 0.3066 & 0.3222 & 0.4057 & 89.13 & 152.6 \\
    & GLEE-Plus (Swin-L / CLIP) & 0.3299 & 0.3563 & 0.4833 & 0.2525 & 0.4811 & 33.12 & 66.43 & 0.2072 & 0.1473 & 0.2331 & 0.2906 & 0.5472 & 23.73 & 76.82 \\
    & OpenSeeD (Swin-L / UniCL) & 0.3565 & 0.4302 & 0.5839 & 0.2590 & 0.3302 & 29.27 & 55.89 & 0.2165 & 0.1658 & 0.3526 & 0.2913 & 0.5189 & 41.97 & 88.59 \\
    & ReLA (Swin-B / BERT) & 0.3757 & 0.3823 & \ph & \best{0.1482} & 0.6509 & 10.10 & \best{25.36} & 0.2915 & 0.2792 & \ph & \second{0.2195} & 0.5660 & 12.28 & 43.43 \\
    \multirow{-8}{*}{\rotatebox[origin=c]{90}{\tiny Language}}
    & BiomedParse (FocalNet / BioCLIP) & 0.3753 & 0.4132 & \ph & 0.2027 & 0.5189 & 13.89 & \second{26.13} & 0.2982 & 0.3029 & \ph & 0.2449 & 0.5000 & 19.72 & 49.92 \\
    \midrule
    & Native MaskDINO (Swin-L, Qwen) & 0.3409 & 0.4407 & 0.5957 & 0.2753 & 0.1981 & 31.90 & 54.45 & 0.3153 & 0.4164 & 0.5540 & 0.3548 & 0.1509 & 44.48 & 63.15 \\
    & Native MaskDINO (Swin-L, CLIP) & 0.3518 & 0.4369 & 0.5917 & 0.2632 & 0.2642 & 31.38 & 55.18 & 0.3142 & 0.3871 & 0.5371 & 0.3131 & 0.2453 & 44.53 & 61.70 \\
    \multirow{-3}{*}{\rotatebox[origin=c]{90}{\tiny Nat.MD}}
    & Native MaskDINO (Swin-L, MedSig) & 0.3589 & 0.4363 & 0.5898 & 0.2510 & 0.3019 & 33.96 & 56.23 & 0.2868 & 0.3284 & 0.4581 & 0.3656 & 0.3113 & 44.75 & 73.82 \\
    \midrule
    \rowcolor{rowtint}
    & \textbf{\method{} (Qwen2.5-7B)} & 0.4489 & 0.4923 & 0.6237 & \second{0.1623} & 0.5943 & \best{5.87} & 32.47 & \best{0.4270} & \best{0.4794} & \best{0.6011} & \best{0.2091} & 0.5283 & \second{7.61} & \best{34.26} \\
    \rowcolor{rowtint}
    & \textbf{\method{} (CLIP ViT-L/14)} & \second{0.4513} & \second{0.5020} & \second{0.6265} & 0.1671 & 0.5755 & \second{6.82} & 31.59 & \second{0.4157} & \second{0.4736} & \second{0.5899} & 0.2306 & 0.4906 & 16.63 & \second{37.60} \\
    \rowcolor{rowtint}
    \multirow{-3}{*}{\rotatebox[origin=c]{90}{\tiny \textbf{Ours}}}
    & \textbf{\method{} (MedSigLIP-448)} & \best{0.4533} & \best{0.5033} & \best{0.6284} & 0.1637 & 0.5849 & 7.59 & 32.00 & 0.3577 & 0.3697 & 0.4902 & 0.2655 & 0.5566 & 9.34 & 56.35 \\
    \bottomrule
  \end{tabular}}
\end{table*}

\paragraph{Implementation Details.}
\method{} builds on MaskDINO~\cite{li2023maskdino} (6 pixel-decoder layers over 5 scales, 9 decoder layers, $K\!=\!1024$ queries, 100 capped denoising queries) initialized from COCO Swin-L weights, replacing the visual backbone with \texttt{PhikonV2FullFTBackbone} (Phikon-v2 ViT-L/16, 304M params; total 351.5M, of which the training-only \texttt{TissueAuxHead} is 1.18M and skipped at inference). Models train for $20{,}000$ iterations (AdamW, batch size 1, base LR $10^{-4}$, weight decay $0.05$, steps at $14.5\text{k}/17.8\text{k}$, BF16 AMP with FP32 master weights, gradient clip $1.0$). All 24 Phikon-v2 blocks fine-tune with LLRD (top $0.2\times$, decay $0.90$), linear DropPath ($0\!\to\!0.05$), 500-step warm-up freeze, and stain-locked D4/H\&E augmentation with native-color cooldown at $16\text{k}$ iterations. Frozen text features are pre-extracted from \textbf{Qwen2.5-7B} ($D_t\!=\!3584$), \textbf{CLIP ViT-L/14} ($D_t\!=\!768$), and \textbf{MedSigLIP-448} ($D_t\!=\!1152$). Official evaluation uses \texttt{score}\,$\ge\!0.15$, class-aware matching, and \texttt{area}\,$\ge\!140$\,px on PUMA ($528$ paired Seen/Unseen queries) vs.\ \texttt{area}\,$\ge\!1$\,px ($1{,}536$ max detections) on PanopTILs.

\paragraph{Baselines and Metrics.}
We compare against four method families: (1)~\emph{Privileged GT-Tissue Oracles} (HoVer-Net, CellViT, MaskDINO filtered by GT tissue maps); (2)~\emph{Unfiltered Closed-Taxonomy} (\emph{Class-Only}) counterparts; (3)~\emph{Eight Direct Language-Conditioned Baselines} receiving identical image+prompt inputs (COSINE~\cite{liu2025cosine}, Mask-Adapter~\cite{li2025maskadapter}, Grounded-SAM2~\cite{ren2024groundedsam}, SAM3~\cite{carion2025sam3}, GLEE-Plus~\cite{wu2024glee}, OpenSeeD~\cite{zhang2023openseed}, ReLA~\cite{liu2023gres} via connected components, and BiomedParse~\cite{zhao2025biomedparse}); and (4)~\emph{Native MaskDINO-Encoder Baselines} retaining native Swin-L inside our role-conditioned framework across Qwen2.5-7B, CLIP, and MedSigLIP. All metrics average per query: \textbf{qPQ@0.5} ($\uparrow$, panoptic quality including negative queries), \textbf{qF1@0.5} ($\uparrow$, thresholded instance F1), \textbf{qAP50} ($\uparrow$, score-ranked precision), \textbf{RVR} ($\downarrow$, Rule Violation Rate---fraction of predicted nuclei violating cell or spatial constraints), \textbf{N-Acc} ($\uparrow$, exact-empty negative accuracy), \textbf{Neg-FP} ($\downarrow$, mean false positives per negative query), and \textbf{Count-MAE} ($\downarrow$, instance count error).

\subsection{Main Quantitative Results on PUMA}
\label{sec:exp_puma}

Table~\ref{tab:puma_main} and Figure~\ref{fig:puma_quant}a report our primary paired comparison on PUMA:
\begin{enumerate}[leftmargin=1.2em, itemsep=1.5pt, topsep=2pt]
  \item \textbf{Matching and surpassing privileged GT-tissue Oracles:} On Seen queries, all three \method{} variants beat \texttt{MaskDINO + GT Oracle} ($0.4850$ qF1, $0.5607$ qAP50) in both instance F1 ($0.4923\text{--}0.5033$) and qAP50 ($0.6237\text{--}0.6284$, $+6.3\text{--}6.8$\,pp), while CLIP ($0.4513$) and MedSigLIP ($0.4533$) even surpass Oracle qPQ ($0.4498$) and halve Neg-FP ($5.87\text{--}7.59$ vs.\ $16.42$) with zero test-time tissue maps.
  \item \textbf{Substantial unseen robustness over external baselines:} External open-vocabulary models collapse sharply under unseen phrasing: OpenSeeD drops $-26.45$\,pp in qF1 ($0.4302\!\to\!0.1658$), GLEE-Plus $-20.90$\,pp ($0.3563\!\to\!0.1473$), SAM3 $-11.79$\,pp, ReLA $-10.30$\,pp, and BiomedParse $-11.03$\,pp ($0.4132\!\to\!0.3029$). COSINE and Mask-Adapter produce zero valid dense nuclear matches ($0.0000$ qF1). By contrast, \method{} (Qwen2.5-7B) achieves \textbf{$0.4794$ Unseen qF1}, \textbf{$0.4270$ Unseen qPQ}, and \textbf{$0.6011$ Unseen qAP50}---beating BiomedParse by \textbf{$+17.65$\,pp qF1} and \textbf{$+12.88$\,pp qPQ} with only a \textbf{$-1.30$\,pp} Seen-to-Unseen qF1 drop.
  \item \textbf{Decisive improvement over Native MaskDINO (Swin-L):} Relative to our framework retaining native Swin-L (Nat.MD block), \method{} with Qwen2.5-7B lifts Seen qPQ by \textbf{$+10.80$\,pp} ($0.3409\!\to\!0.4489$), Unseen qPQ by \textbf{$+11.17$\,pp} ($0.3153\!\to\!0.4270$), Unseen qF1 by \textbf{$+6.30$\,pp}, cuts Unseen RVR by \textbf{$-14.57$\,pp} ($0.3548\!\to\!0.2091$), and slashes Unseen Neg-FP nearly $6\times$ ($44.48\!\to\!7.61$).
  \item \textbf{Cross-encoder behavior:} All three text encoders perform identically on Seen ($0.4489\text{--}0.4533$ qPQ), confirming visual-side consistency, while Qwen2.5-7B ($0.4270$ Unseen qPQ) and CLIP ($0.4157$) generalize far more robustly than compact MedSigLIP-448 ($0.3577$).
\end{enumerate}

\begin{table*}[t]
  \centering
  \caption{\textbf{Main quantitative comparison on PanopTILs (TCGA-BRCA, patient-isolated paired Seen/Unseen queries) [Placeholder].} Exact mirror of PUMA Table~\ref{tab:puma_main} across all baseline families, native MaskDINO-SwinL, and \method{}, evaluated under PanopTILs small-TIL policy (\texttt{area}\,$\ge\!1$\,px, $1{,}536$ max detections). All \ph{} cells are standardized placeholders.}
  \label{tab:pano_main}
  \setlength{\tabcolsep}{2.9pt}
  \renewcommand{\arraystretch}{0.98}
  \scriptsize
  \resizebox{\textwidth}{!}{%
  \begin{tabular}{@{}ll|ccccccc|ccccccc@{}}
    \toprule
    & & \multicolumn{7}{c|}{\textbf{Seen Reference Prompts (PanopTILs Paired)}} & \multicolumn{7}{c}{\textbf{Unseen Paraphrased Prompts (PanopTILs Paired)}} \\
    \cmidrule(lr){3-9} \cmidrule(lr){10-16}
    \textbf{Grp} & \textbf{Method (Backbone / Text)} & \textbf{qPQ}$\uparrow$ & \textbf{qF1}$\uparrow$ & \textbf{qAP50}$\uparrow$ & \textbf{RVR}$\downarrow$ & \textbf{N-Acc}$\uparrow$ & \textbf{NegFP}$\downarrow$ & \textbf{MAE}$\downarrow$ & \textbf{qPQ}$\uparrow$ & \textbf{qF1}$\uparrow$ & \textbf{qAP50}$\uparrow$ & \textbf{RVR}$\downarrow$ & \textbf{N-Acc}$\uparrow$ & \textbf{NegFP}$\downarrow$ & \textbf{MAE}$\downarrow$ \\
    \midrule
    \rowcolor{oracletint}
    & MaskDINO + GT Oracle (Swin-L) & \ph & \ph & \ph & \ph & \ph & \ph & \ph & \ph & \ph & \ph & \ph & \ph & \ph & \ph \\
    \rowcolor{oracletint}
    \multirow{-2}{*}{\rotatebox[origin=c]{90}{\tiny Oracle}}
    & HoVer-Net + GT Oracle (R50) & \ph & \ph & \ph & \ph & \ph & \ph & \ph & \ph & \ph & \ph & \ph & \ph & \ph & \ph \\
    \rowcolor{oracletint}
    & CellViT + GT Oracle (ViT-256) & \ph & \ph & \ph & \ph & \ph & \ph & \ph & \ph & \ph & \ph & \ph & \ph & \ph & \ph \\
    \midrule
    & Native MaskDINO (Class-Only) & \ph & \ph & \ph & \ph & \ph & \ph & \ph & \ph & \ph & \ph & \ph & \ph & \ph & \ph \\
    \multirow{-2}{*}{\rotatebox[origin=c]{90}{\tiny Cls}}
    & HoVer-Net (Class-Only) & \ph & \ph & \ph & \ph & \ph & \ph & \ph & \ph & \ph & \ph & \ph & \ph & \ph & \ph \\
    & CellViT (Class-Only) & \ph & \ph & \ph & \ph & \ph & \ph & \ph & \ph & \ph & \ph & \ph & \ph & \ph & \ph \\
    \midrule
    & COSINE (ConvNeXt / CLIP) & \ph & \ph & \ph & \ph & \ph & \ph & \ph & \ph & \ph & \ph & \ph & \ph & \ph & \ph \\
    & Mask-Adapter (ConvNeXt / CLIP) & \ph & \ph & \ph & \ph & \ph & \ph & \ph & \ph & \ph & \ph & \ph & \ph & \ph & \ph \\
    & Grounded-SAM2 (Swin-T+SAM2) & \ph & \ph & \ph & \ph & \ph & \ph & \ph & \ph & \ph & \ph & \ph & \ph & \ph & \ph \\
    & SAM3 (ViT-H / Text) & \ph & \ph & \ph & \ph & \ph & \ph & \ph & \ph & \ph & \ph & \ph & \ph & \ph & \ph \\
    & GLEE-Plus (Swin-L / CLIP) & \ph & \ph & \ph & \ph & \ph & \ph & \ph & \ph & \ph & \ph & \ph & \ph & \ph & \ph \\
    & OpenSeeD (Swin-L / UniCL) & \ph & \ph & \ph & \ph & \ph & \ph & \ph & \ph & \ph & \ph & \ph & \ph & \ph & \ph \\
    & ReLA (Swin-B / BERT) & \ph & \ph & \ph & \ph & \ph & \ph & \ph & \ph & \ph & \ph & \ph & \ph & \ph & \ph \\
    \multirow{-8}{*}{\rotatebox[origin=c]{90}{\tiny Language}}
    & BiomedParse (FocalNet / BioCLIP) & \ph & \ph & \ph & \ph & \ph & \ph & \ph & \ph & \ph & \ph & \ph & \ph & \ph & \ph \\
    \midrule
    & Native MaskDINO (Swin-L, Qwen) & \ph & \ph & \ph & \ph & \ph & \ph & \ph & \ph & \ph & \ph & \ph & \ph & \ph & \ph \\
    & Native MaskDINO (Swin-L, CLIP) & \ph & \ph & \ph & \ph & \ph & \ph & \ph & \ph & \ph & \ph & \ph & \ph & \ph & \ph \\
    \multirow{-3}{*}{\rotatebox[origin=c]{90}{\tiny Nat.MD}}
    & Native MaskDINO (Swin-L, MedSig) & \ph & \ph & \ph & \ph & \ph & \ph & \ph & \ph & \ph & \ph & \ph & \ph & \ph & \ph \\
    \midrule
    \rowcolor{rowtint}
    & \textbf{\method{} (Qwen2.5-7B)} & \ph & \ph & \ph & \ph & \ph & \ph & \ph & \ph & \ph & \ph & \ph & \ph & \ph & \ph \\
    \rowcolor{rowtint}
    & \textbf{\method{} (CLIP ViT-L/14)} & \ph & \ph & \ph & \ph & \ph & \ph & \ph & \ph & \ph & \ph & \ph & \ph & \ph & \ph \\
    \rowcolor{rowtint}
    \multirow{-3}{*}{\rotatebox[origin=c]{90}{\tiny \textbf{Ours}}}
    & \textbf{\method{} (MedSigLIP-448)} & \ph & \ph & \ph & \ph & \ph & \ph & \ph & \ph & \ph & \ph & \ph & \ph & \ph & \ph \\
    \bottomrule
  \end{tabular}}
\end{table*}

\subsection{PanopTILs Evaluation Protocol and Benchmark Matrix}
\label{sec:exp_pano}

Table~\ref{tab:pano_main} mirrors Table~\ref{tab:puma_main} for PanopTILs breast cancer ($1{,}093 / 275 / 341$ patient-isolated ROIs, up to $1{,}402$ nuclei/ROI). Two domain adaptations ensure valid clinical scoring: (i) evaluating at \texttt{area}\,$\ge\!1$\,px preserves small lymphocytes/active TILs ($9.5\text{--}10.2\%$ fall under $140$\,px), and (ii) \texttt{TissueAuxHead} predicts PanopTILs' four core compartments (\emph{tumor}, \emph{stroma}, \emph{dense TIL infiltrate}, \emph{necrosis/debris}) while masking excluded/white zones to ignore index $255$. Table~\ref{tab:pano_main} and Figure~\ref{fig:pano_placeholder} hold aligned placeholder slots for all PanopTILs entries.

\subsection{Linguistic Stress-Test and Role-Parsing Analysis}
\label{sec:exp_stress}

\begin{table}[t]
  \centering
  \caption{\textbf{Unseen linguistic stress-test and role-parsing accuracy on PUMA (and PanopTILs placeholder).} Each PUMA subset has 176 paired queries; $\Delta$qF1 compares against the identical 176 Seen queries. Seen All-3 role accuracy is $100.0\% / 99.2\% / 99.6\%$ (Qwen / CLIP / MedSig).}
  \label{tab:stress_test}
  \setlength{\tabcolsep}{2.8pt}
  \renewcommand{\arraystretch}{1.02}
  \scriptsize
  \resizebox{\linewidth}{!}{%
  \begin{tabular}{@{}llccccc@{}}
    \toprule
    \textbf{Encoder} & \textbf{Stress Subset} & \textbf{qPQ}$\uparrow$ & \textbf{qF1}$\uparrow$ & \textbf{qAP50}$\uparrow$ & \textbf{RVR}$\downarrow$ & \textbf{$\Delta$qF1} \\
    \midrule
    \multicolumn{7}{@{}l}{\textit{PUMA --- Paired Unseen Linguistic Subsets (176 queries each)}} \\
    \multirow{3}{*}{\textbf{Qwen2.5-7B}}
      & Lexical Sub. & 0.4610 & 0.5045 & 0.6219 & 0.1805 & $-0.0006$ \\
      & Order Inversion & 0.4412 & 0.5003 & 0.6327 & 0.2069 & $-0.0014$ \\
      & Hard Free & 0.3790 & 0.4334 & 0.5488 & 0.2405 & $-0.0367$ \\
    \midrule
    \multirow{3}{*}{\textbf{CLIP ViT-L/14}}
      & Lexical Sub. & 0.4730 & 0.5145 & 0.6313 & 0.1662 & $-0.0002$ \\
      & Order Inversion & 0.4132 & 0.4659 & 0.5829 & 0.2537 & $-0.0482$ \\
      & Hard Free & 0.3611 & 0.4402 & 0.5555 & 0.2711 & $-0.0370$ \\
    \midrule
    \multirow{3}{*}{\textbf{MedSigLIP-448}}
      & Lexical Sub. & 0.3635 & 0.3639 & 0.4681 & 0.2729 & $-0.1545$ \\
      & Order Inversion & 0.4133 & 0.4359 & 0.5742 & 0.1890 & $-0.0818$ \\
      & Hard Free & 0.2962 & 0.3098 & 0.4288 & 0.3379 & $-0.1642$ \\
    \midrule
    \multicolumn{7}{@{}l}{\textit{PUMA --- Unseen Role Accuracy (528 Queries: All-3 / Cell / Tissue / Rel.)}} \\
    \textbf{Qwen2.5-7B} & Overall Unseen & \multicolumn{5}{c}{\best{83.3\%} / 98.5\% / \best{90.2\%} / \best{87.3\%}} \\
    \textbf{CLIP ViT-L/14} & Overall Unseen & \multicolumn{5}{c}{70.1\% / \best{98.7\%} / 82.4\% / 76.5\%} \\
    \textbf{MedSigLIP-448} & Overall Unseen & \multicolumn{5}{c}{64.0\% / 83.0\% / 83.9\% / 73.9\%} \\
    \midrule
    \multicolumn{7}{@{}l}{\textit{PanopTILs --- Unseen Stress Subsets \& Role Accuracy (Placeholder)}} \\
    Qwen / CLIP / MedSig & Lex. / Ord. / Free & \ph & \ph & \ph & \ph & \ph \\
    \bottomrule
  \end{tabular}}
\end{table}

\begin{figure*}[t]
  \centering
  \includegraphics[width=0.96\textwidth]{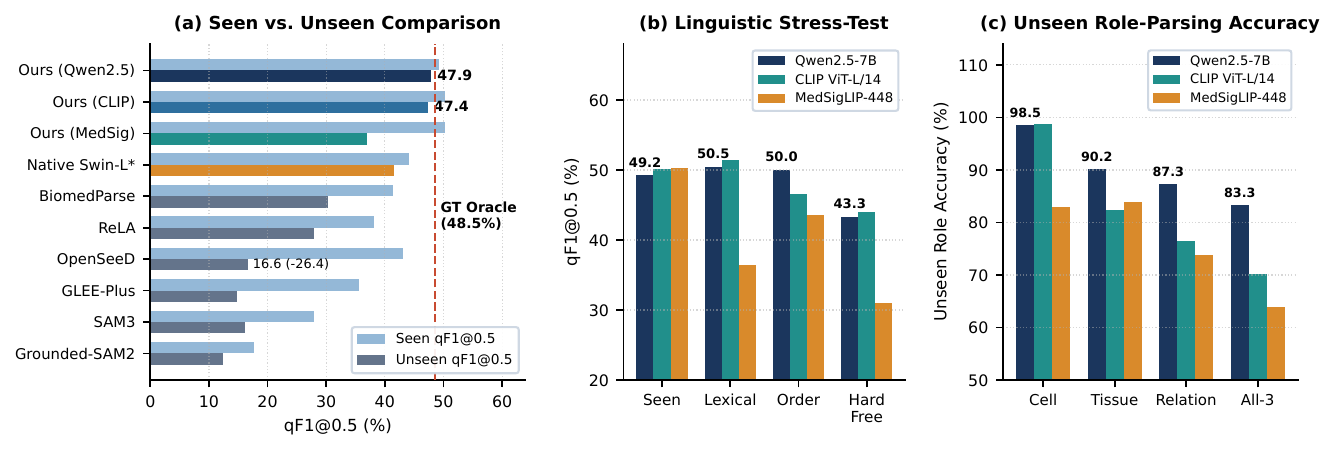}
  \caption{\textbf{Quantitative analysis on PUMA (528 paired Seen/Unseen queries).} \emph{(a)} Seen vs.\ Unseen qF1@0.5 across external baselines, Native MaskDINO (Swin-L*), and \method{}; dashed line shows GT-tissue Oracle ($48.5\%$). \emph{(b)} Unseen linguistic stress-test (\texttt{Lexical}, \texttt{Order}, \texttt{Hard Free}) across three text encoders. \emph{(c)} Unseen role-parsing accuracy (\texttt{Cell}, \texttt{Tissue}, \texttt{Relation}, and \texttt{All-3} exact match) across the three frozen text encoders.}
  \label{fig:puma_quant}
\end{figure*}

Table~\ref{tab:stress_test} and Figure~\ref{fig:puma_quant}b,c stratify PUMA's 528 Unseen queries into \texttt{Lexical} ($176$), \texttt{Order} ($176$), and \texttt{Hard Free} ($176$) subsets alongside explicit role-head accuracy. Two insights stand out: (i)~\textbf{Qwen2.5-7B suffers virtually zero drop on lexical and syntactic shifts} ($\Delta\text{qF1}\!=\!-0.06$\,pp on \texttt{Lexical} and $-0.14$\,pp on \texttt{Order}), reaching \textbf{$83.3\%$ All-3} unseen role accuracy ($98.5\%$ cell, $90.2\%$ tissue, $87.3\%$ relation) and retaining $0.4334$ qF1 even on complex multi-clause \texttt{Hard Free} queries ($\Delta\text{qF1}\!=\!-3.67$\,pp). (ii)~\textbf{Encoder trade-offs reflect pretraining structure:} CLIP matches Qwen on lexical substitution ($\Delta\text{qF1}\!=\!-0.02$\,pp, $98.7\%$ cell accuracy) but loses $-4.82$\,pp under clause inversion, whereas MedSigLIP-448 degrades steeply on unseen cytological synonyms ($83.0\%$ cell accuracy, $-15.45$\,pp on \texttt{Lexical}), demonstrating the value of rich causal LLM representations for compositional pathology syntax.

\subsection{Computational Efficiency and Multi-Query Amortization}
\label{sec:exp_efficiency}

Although \method{} replaces Swin-L ($233.8\text{M}$ total parameters) with Phikon-v2 ViT-L/16 plus our lightweight CNN stem ($2.47\text{M}$) and SimpleFPN ($5.8\text{M}$), totaling $351.5\text{M}$ parameters ($350.3\text{M}$ active at inference since \texttt{TissueAuxHead}'s $1.18\text{M}$ parameters are bypassed), the visual encoder and 5-scale pixel decoder depend \emph{exclusively} on the H\&E ROI $\mathbf{I}$ and are strictly independent of the text prompt $\phi$. Consequently, in practical pathology workflows where a clinician issues multiple queries against the same field of view (e.g., sequentially querying lymphocytes in tumor, histiocytes in stroma, and viable tumor outside necrosis), visual features $\{\mathbf{M}_0,\dots,\mathbf{M}_4,\mathbf{M}_{\text{mask}}\}$ are computed once per ROI and reused across all subsequent prompts---restricting per-query runtime to only the lightweight 5-layer role reader ($2.77\text{M}$ params), FiLM adapter ($0.40\text{M}$ params), and 9-layer MaskDINO decoder ($123$\,GFLOPS per query).

\subsection{Qualitative Visual Analysis}
\label{sec:exp_qual}

\begin{figure*}[t]
  \centering
  \includegraphics[width=0.92\textwidth]{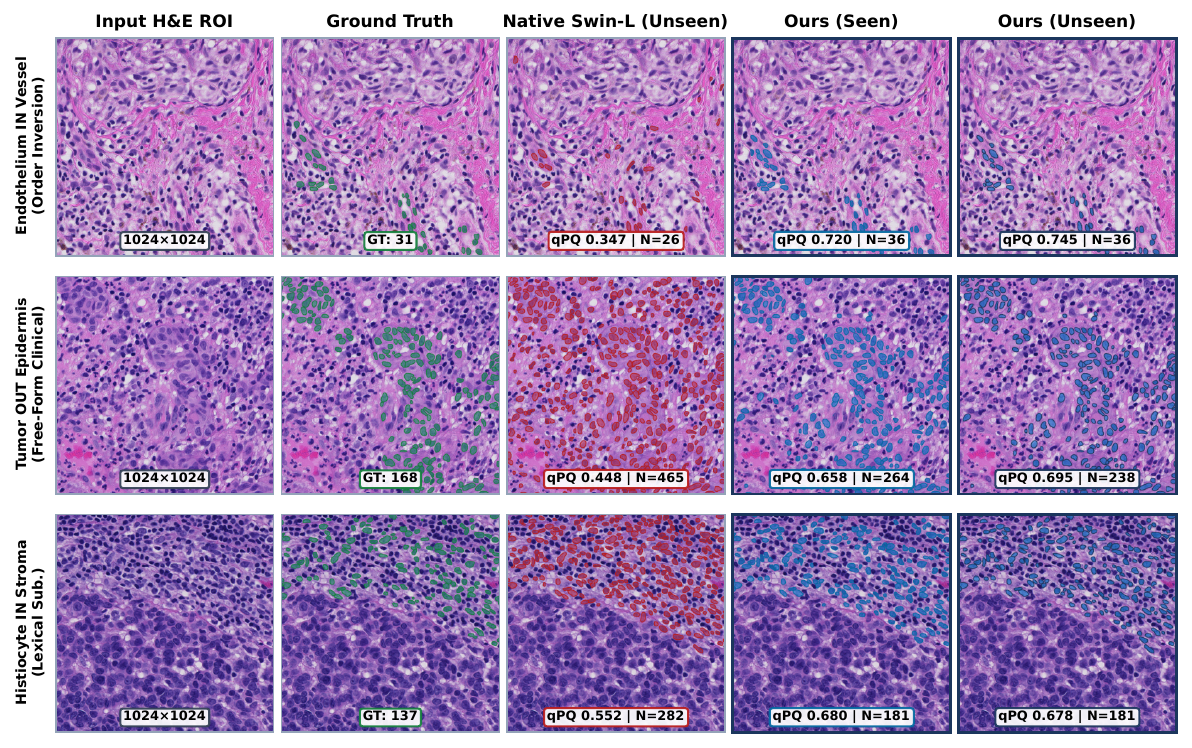}
  \caption{\textbf{Qualitative comparison on PUMA test ROIs across three unseen linguistic stress regimes (Qwen2.5-7B).} Columns: Input H\&E ROI, Ground Truth (green), Native MaskDINO Swin-L under the unseen prompt (red), and \method{} under Seen and paired Unseen prompts (blue). Badges show \texttt{qPQ@0.5} and count ($N$). \method{} maintains sharp boundaries, obeys spatial constraints, and stays invariant across seen and unseen clinical wording.}
  \label{fig:puma_qual}
\end{figure*}

Figure~\ref{fig:puma_qual} visualizes three diverse PUMA test queries spanning inclusion/exclusion relations and all three unseen stress styles:
\begin{itemize}[leftmargin=1.2em, itemsep=1.5pt, topsep=2pt]
  \item \textbf{Row 1 --- Endothelium in Blood Vessel (\texttt{Order} inversion):} Native Swin-L confuses elongated vessel-lining endothelial nuclei with stromal fibroblasts (\texttt{qPQ}\,$=\!0.347$), whereas \method{} leverages its dual-scale Phikon-v2 and vascular tissue semantics to isolate endothelial cells cleanly under both Seen (\texttt{qPQ}\,$=\!0.720$) and order-inverted Unseen phrasing (\texttt{qPQ}\,$=\!0.745$, $N\!=\!36$ vs.\ GT $31$).
  \item \textbf{Row 2 --- Tumor outside Epidermis (\texttt{Hard Free} clinical exclusion):} Because native Swin-L conflates epidermal regions with melanoma nests, it emits severe false positives across the epidermal layer ($N\!=\!465$ vs.\ GT $168$, \texttt{qPQ}\,$=\!0.448$). \method{} cleanly suppresses epidermal nuclei under both concise Seen wording (\texttt{qPQ}\,$=\!0.658$) and a long, multi-clause free-form exclusion instruction (\texttt{qPQ}\,$=\!0.695$, $+24.7$\,pp over Swin-L).
  \item \textbf{Row 3 --- Histiocyte in Stroma (\texttt{Lexical} substitution):} Native Swin-L over-predicts densely across the tumor--stroma interface ($N\!=\!282$ vs.\ GT $137$, \texttt{qPQ}\,$=\!0.552$). \method{} adheres tightly to the stromal compartment and yields nearly identical segmentations between Seen (\texttt{qPQ}\,$=\!0.680$) and synonym-substituted Unseen phrasing (\texttt{qPQ}\,$=\!0.678$, $N\!=\!181$).
\end{itemize}

\begin{figure*}[t]
  \centering
  \includegraphics[width=0.88\textwidth]{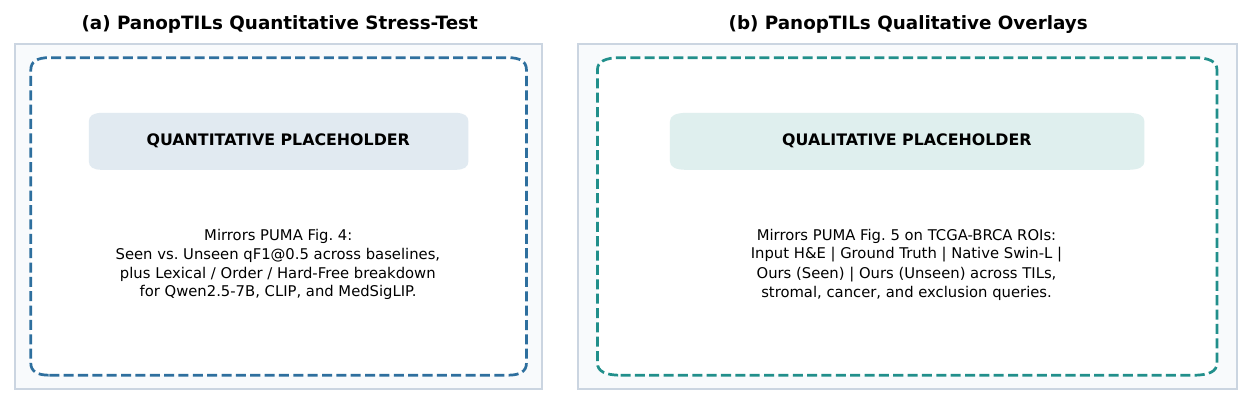}
  \caption{\textbf{PanopTILs quantitative stress-test and qualitative segmentation overview [Placeholder].} Reserved layout mirroring Figures~\ref{fig:puma_quant} and~\ref{fig:puma_qual} on TCGA-BRCA breast cancer ROIs across TILs, stromal, epithelial, and exclusion queries.}
  \label{fig:pano_placeholder}
\end{figure*}

Figure~\ref{fig:pano_placeholder} reserves the corresponding quantitative stress-test and qualitative segmentation showcase for PanopTILs breast cancer ROIs, mirroring the exact layout of Figures~\ref{fig:puma_quant} and~\ref{fig:puma_qual} across dense stromal TILs, cancer epithelial nests, and compartment exclusion prompts.

\section{Discussion and Conclusion}
\label{sec:conclusion}

We investigated semantics-guided spatial nuclei instance segmentation in computational pathology and established that the accuracy ceiling of existing frameworks stems from two orthogonal bottlenecks: generic natural-image visual encoders (exemplified by MaskDINO's native COCO-pretrained Swin-L backbone) suffer severe cytological confusion and mesoscale tissue blindness, while monolithic or unconstrained text conditioning memorizes surface phrasing templates and collapses under unseen clinical paraphrasing. To address both limitations from first principles, we proposed \textbf{\method}, a unified end-to-end architecture that couples a \emph{Dual-Scale Pathology-Grounded Visual Encoder}---uniting full-parameter LLRD fine-tuned Phikon-v2 across $40\times$ overlapping raised-cosine tiles and a $20\times$ global context view, a high-frequency stride-4/8 CNN spatial prior stem, and a zero-inference-cost decoupled compartment supervision head---with \emph{Coarse-to-Fine Dual-Branch Semantic Guidance}. Powered by a span-supervised gated role reader with a frozen \texttt{<no\_tissue>} anchor, explicit cell, tissue, and relation slots drive both coarse regional memory FiLM modulation and fine instance-level iterative decoding.

Across strictly paired seen and unseen clinical-phrasing benchmarks on PUMA melanoma with three frozen text encoders, \method{} matches or surpasses privileged GT-tissue Oracle pipelines on seen queries (reaching up to $0.503$ qF1@0.5 / $0.628$ qAP50 without any test-time tissue map) and achieves $0.479$ qF1@0.5 / $0.427$ qPQ@0.5 on unseen paraphrases---outperforming the strongest external language-guided baseline by $+17.7$\,pp Unseen qF1@0.5 while restricting the seen-to-unseen generalization drop to just $-1.3$\,pp. Leak-free t-SNE manifold analysis and cross-encoder linguistic stress tests further confirm how pathology-grounded visual encoding and explicit tri-role parsing cooperate along the visual--linguistic causal chain, while image-only visual encoding amortizes seamlessly across multi-query pathology sessions.

\paragraph{Limitations and Biological Bounds.}
Three principled limitations define clear avenues for future work. First, routine single-frame H\&E morphology imposes an intrinsic visual separability ceiling on biologically overlapping nuclear pairs---most notably karyorrhectic apoptotic bodies versus segmented neutrophils and dense lymphocyte--histiocyte--stromal transitions---where even pathology foundation models exhibit finite pairwise separation; integrating calibrated uncertainty estimates or hierarchical lineage reporting represents a practical clinical safeguard. Second, while \method{} generalizes strongly across lexical, syntactic, and free-form paraphrases of trained clinical rules, zero-shot generalization to entirely novel $(\text{cell}, \text{tissue}, \text{relation})$ tuples (such as the four held-out composition rules on PUMA and PanopTILs) remains substantially harder than paraphrasing, motivating explicit cross-modal spatial gating in deep decoder layers so tissue and relation slots retain stronger influence through final mask refinement. Third, extending validation across multi-center whole-slide cohorts and completing the aligned PanopTILs breast-cancer benchmark will further verify cross-organ transfer under diverse staining protocols and ultra-dense cellular microenvironments.

\paragraph{Clinical Outlook.}
By decoupling visual cytomorphological grounding from explicit tri-role clinical language parsing, \method{} moves computational pathology from rigid whole-image cell inventories toward auditable, prompt-driven microenvironmental quantification---enabling pathologists to express flexible diagnostic and biomarker queries directly in natural clinical language without requiring test-time tissue masks or task-specific post-processing scripts.

\clearpage
{\small
\bibliographystyle{plainnat}
\bibliography{references}

\begin{thebibliography}{35}
\providecommand{\natexlab}[1]{#1}
\providecommand{\url}[1]{\texttt{#1}}
\expandafter\ifx\csname urlstyle\endcsname\relax
  \providecommand{\doi}[1]{doi: #1}\else
  \providecommand{\doi}{doi: \begingroup \urlstyle{rm}\Url}\fi

\bibitem[Carion et~al.(2025)Carion, Gustafson, Hu, Debnath, Hu, Suris, Ryali, Alwala, Khedr, Huang, Lei, Ma, Guo, Kalla, Marks, Greer, Wang, Sun, R{\"a}dle, Afouras, Mavroudi, Xu, Wu, Zhou, Momeni, Hazra, Ding, Vaze, Porcher, Li, Li, Kamath, Cheng, Doll{\'a}r, Ravi, Saenko, Zhang, and Feichtenhofer]{carion2025sam3}
Nicolas Carion, Laura Gustafson, Yuan-Ting Hu, Shoubhik Debnath, Ronghang Hu, Didac Suris, Chaitanya Ryali, Kalyan~Vasudev Alwala, Haitham Khedr, Andrew Huang, Jie Lei, Tengyu Ma, Baishan Guo, Arpit Kalla, Markus Marks, Joseph Greer, Meng Wang, Peize Sun, Roman R{\"a}dle, Triantafyllos Afouras, Effrosyni Mavroudi, Katherine Xu, Tsung-Han Wu, Yu~Zhou, Liliane Momeni, Rishi Hazra, Shuangrui Ding, Sagar Vaze, Francois Porcher, Feng Li, Siyuan Li, Aishwarya Kamath, Ho~Kei Cheng, Piotr Doll{\'a}r, Nikhila Ravi, Kate Saenko, Pengchuan Zhang, and Christoph Feichtenhofer.
\newblock {SAM} 3: Segment anything with concepts.
\newblock \emph{arXiv preprint arXiv:2511.16719}, 2025.

\bibitem[Chen et~al.(2023)Chen, Duan, Wang, He, Lu, Dai, and Qiao]{chen2022vitadapter}
Zhe Chen, Yuchen Duan, Wenhai Wang, Junjun He, Tong Lu, Jifeng Dai, and Yu~Qiao.
\newblock Vision transformer adapter for dense predictions.
\newblock In \emph{International Conference on Learning Representations (ICLR)}, 2023.

\bibitem[Cheng et~al.(2022)Cheng, Misra, Schwing, Kirillov, and Girdhar]{cheng2022mask2former}
Bowen Cheng, Ishan Misra, Alexander~G. Schwing, Alexander Kirillov, and Rohit Girdhar.
\newblock Masked-attention mask transformer for universal image segmentation.
\newblock In \emph{Proceedings of the IEEE/CVF Conference on Computer Vision and Pattern Recognition (CVPR)}, pages 1290--1299, 2022.

\bibitem[Filiot et~al.(2024)Filiot, Jacob, Mac~Kain, and Saillard]{filiot2024phikonv2}
Alexandre Filiot, Paul Jacob, Alice Mac~Kain, and Charlie Saillard.
\newblock Phikon-v2, a large and public feature extractor for biomarker prediction.
\newblock \emph{arXiv preprint arXiv:2409.09173}, 2024.

\bibitem[Graham et~al.(2019)Graham, Vu, Raza, Azam, Tsang, Kwak, and Rajpoot]{graham2019hovernet}
Simon Graham, Quoc~Dang Vu, Shan E~Ahmed Raza, Ayesha Azam, Yee~Wah Tsang, Jin~Tae Kwak, and Nasir Rajpoot.
\newblock {HoVer-Net}: Simultaneous segmentation and classification of nuclei in multi-tissue histology images.
\newblock \emph{Medical Image Analysis}, 58:\penalty0 101563, 2019.

\bibitem[He et~al.(2017)He, Gkioxari, Doll{\'a}r, and Girshick]{he2017maskrcnn}
Kaiming He, Georgia Gkioxari, Piotr Doll{\'a}r, and Ross Girshick.
\newblock Mask {R-CNN}.
\newblock In \emph{Proceedings of the IEEE International Conference on Computer Vision (ICCV)}, pages 2961--2969, 2017.

\bibitem[H{\"o}rst et~al.(2024)H{\"o}rst, Rempe, Heine, Seibold, Keyl, Baldini, Ugurel, Siveke, Gr{\"u}nwald, Egger, and Kleesiek]{horst2024cellvit}
Fabian H{\"o}rst, Moritz Rempe, Lukas Heine, Constantin Seibold, Julius Keyl, Giulia Baldini, Selma Ugurel, Jens Siveke, Barbara Gr{\"u}nwald, Jan Egger, and Jens Kleesiek.
\newblock {CellViT}: Vision transformers for precise cell segmentation and classification.
\newblock \emph{Medical Image Analysis}, 94:\penalty0 103143, 2024.

\bibitem[Hu et~al.(2022)Hu, Shen, Wallis, Allen-Zhu, Li, Wang, Wang, and Chen]{hu2022lora}
Edward~J. Hu, Yelong Shen, Phillip Wallis, Zeyuan Allen-Zhu, Yuanzhi Li, Shean Wang, Lu~Wang, and Weizhu Chen.
\newblock {LoRA}: Low-rank adaptation of large language models.
\newblock In \emph{International Conference on Learning Representations (ICLR)}, 2022.

\bibitem[Kamath et~al.(2021)Kamath, Singh, LeCun, Synnaeve, Misra, and Carion]{kamath2021mdetr}
Aishwarya Kamath, Mannat Singh, Yann LeCun, Gabriel Synnaeve, Ishan Misra, and Nicolas Carion.
\newblock {MDETR}: Modulated detection for end-to-end multi-modal understanding.
\newblock In \emph{Proceedings of the IEEE/CVF International Conference on Computer Vision (ICCV)}, pages 1780--1790, 2021.

\bibitem[Lai et~al.(2024)Lai, Tian, Chen, Li, Yuan, Liu, and Jia]{lai2024lisa}
Xin Lai, Zhuotao Tian, Yukang Chen, Yanwei Li, Yuhui Yuan, Shu Liu, and Jiaya Jia.
\newblock {LISA}: Reasoning segmentation via large language model.
\newblock In \emph{Proceedings of the IEEE/CVF Conference on Computer Vision and Pattern Recognition (CVPR)}, pages 9579--9589, 2024.

\bibitem[Li et~al.(2023)Li, Zhang, Xu, Liu, Zhang, Ni, and Shum]{li2023maskdino}
Feng Li, Hao Zhang, Huaizhe Xu, Shilong Liu, Lei Zhang, Lionel~M. Ni, and Heung-Yeung Shum.
\newblock Mask {DINO}: Towards a unified transformer-based framework for object detection and segmentation.
\newblock In \emph{Proceedings of the IEEE/CVF Conference on Computer Vision and Pattern Recognition (CVPR)}, pages 3041--3050, 2023.

\bibitem[Li et~al.(2022)Li, Mao, Girshick, and He]{li2022vitdet}
Yanghao Li, Hanzi Mao, Ross Girshick, and Kaiming He.
\newblock Exploring plain vision transformer backbones for object detection.
\newblock In \emph{Proceedings of the European Conference on Computer Vision (ECCV)}, pages 280--296, 2022.

\bibitem[Li et~al.(2025)Li, Xiong, Gao, Liu, and Wang]{li2025maskadapter}
Yongkang Li, Tianheng Xiong, Ming Gao, Wenyu Liu, and Xinggang Wang.
\newblock Mask-adapter: The devil is in the masks for open-vocabulary segmentation.
\newblock In \emph{Proceedings of the IEEE/CVF Conference on Computer Vision and Pattern Recognition (CVPR)}, 2025.

\bibitem[Liu et~al.(2023)Liu, Ding, and Jiang]{liu2023gres}
Chang Liu, Henghui Ding, and Xudong Jiang.
\newblock {GRES}: Generalized referring expression segmentation.
\newblock In \emph{Proceedings of the IEEE/CVF Conference on Computer Vision and Pattern Recognition (CVPR)}, pages 23592--23601, 2023.

\bibitem[Liu et~al.(2024{\natexlab{a}})Liu, Zeng, Ren, Li, Zhang, Yang, Jiang, Li, Yang, Su, Zhu, and Zhang]{liu2024groundingdino}
Shilong Liu, Zhaoyang Zeng, Tianhe Ren, Feng Li, Hao Zhang, Jie Yang, Qing Jiang, Chunyuan Li, Jianwei Yang, Hang Su, Jun Zhu, and Lei Zhang.
\newblock Grounding {DINO}: Marrying {DINO} with grounded pre-training for open-set object detection.
\newblock In \emph{Proceedings of the European Conference on Computer Vision (ECCV)}, pages 38--55, 2024{\natexlab{a}}.

\bibitem[Liu et~al.(2024{\natexlab{b}})Liu, Amgad, More, Rathore, Salgado, and Cooper]{liu2024panoptils}
Siqi Liu, Mohamed Amgad, Deeptej More, Muhammad~A. Rathore, Roberto Salgado, and Lee A.~D. Cooper.
\newblock A panoptic segmentation dataset and deep-learning approach for explainable scoring of tumor-infiltrating lymphocytes.
\newblock \emph{npj Breast Cancer}, 10\penalty0 (1):\penalty0 52, 2024{\natexlab{b}}.

\bibitem[Liu et~al.(2025)Liu, Wang, and Zhang]{liu2025cosine}
Yuchen Liu, Zhaoyang Wang, and Wenqiang Zhang.
\newblock {COSINE}: Continual open-vocabulary segmentation via semantic-invariant embedding.
\newblock In \emph{Proceedings of the IEEE/CVF Conference on Computer Vision and Pattern Recognition (CVPR)}, 2025.

\bibitem[Liu et~al.(2021)Liu, Lin, Cao, Hu, Wei, Zhang, Lin, and Guo]{liu2021swin}
Ze~Liu, Yutong Lin, Yue Cao, Han Hu, Yixuan Wei, Zheng Zhang, Stephen Lin, and Baining Guo.
\newblock Swin transformer: Hierarchical vision transformer using shifted windows.
\newblock In \emph{Proceedings of the IEEE/CVF International Conference on Computer Vision (ICCV)}, pages 10012--10022, 2021.

\bibitem[Ma et~al.(2024)Ma, He, Li, Han, You, and Wang]{ma2024medsam}
Jun Ma, Yuting He, Feifei Li, Lin Han, Chenyu You, and Bo~Wang.
\newblock Segment anything in medical images.
\newblock \emph{Nature Communications}, 15\penalty0 (1):\penalty0 654, 2024.

\bibitem[Oquab et~al.(2024)Oquab, Darcet, Moutakanni, Vo, Szafraniec, Khalidov, Fernandez, Haziza, Massa, El-Nouby, et~al.]{oquab2024dinov2}
Maxime Oquab, Timoth{\'e}e Darcet, Th{\'e}o Moutakanni, Huy Vo, Marc Szafraniec, Vasil Khalidov, Pierre Fernandez, Daniel Haziza, Francisco Massa, Alaaeldin El-Nouby, et~al.
\newblock {DINOv2}: Learning robust visual features without supervision.
\newblock \emph{Transactions on Machine Learning Research (TMLR)}, 2024.

\bibitem[Perez et~al.(2018)Perez, Strub, de~Vries, Dumoulin, and Courville]{perez2018film}
Ethan Perez, Florian Strub, Harm de~Vries, Vincent Dumoulin, and Aaron Courville.
\newblock {FiLM}: Visual reasoning with a general conditioning layer.
\newblock In \emph{Proceedings of the AAAI Conference on Artificial Intelligence}, pages 3942--3951, 2018.

\bibitem[Radford et~al.(2021)Radford, Kim, Hallacy, Ramesh, Goh, Agarwal, Sastry, Askell, Mishkin, Clark, Krueger, and Sutskever]{radford2021clip}
Alec Radford, Jong~Wook Kim, Chris Hallacy, Aditya Ramesh, Gabriel Goh, Sandhini Agarwal, Girish Sastry, Amanda Askell, Pamela Mishkin, Jack Clark, Gretchen Krueger, and Ilya Sutskever.
\newblock Learning transferable visual models from natural language supervision.
\newblock In \emph{International Conference on Machine Learning (ICML)}, pages 8748--8763, 2021.

\bibitem[Ravi et~al.(2024)Ravi, Gabeur, Hu, Hu, Ryali, Ma, Khedr, R{\"a}dle, Rolland, Gustafson, Mintun, Pan, Alwala, Carion, Wu, Girshick, Doll{\'a}r, and Feichtenhofer]{ravi2024sam2}
Nikhila Ravi, Valentin Gabeur, Yuan-Ting Hu, Ronghang Hu, Chaitanya Ryali, Tengyu Ma, Haitham Khedr, Roman R{\"a}dle, Chloe Rolland, Laura Gustafson, Eric Mintun, Junting Pan, Kalyan~Vasudev Alwala, Nicolas Carion, Chao-Yuan Wu, Ross Girshick, Piotr Doll{\'a}r, and Christoph Feichtenhofer.
\newblock {SAM} 2: Segment anything in images and videos.
\newblock \emph{arXiv preprint arXiv:2408.00714}, 2024.

\bibitem[Ren et~al.(2024)Ren, Liu, Zeng, Lin, Li, Cao, Chen, Huang, Chen, Yan, Zeng, Zhang, Li, Yang, Li, Jiang, and Zhang]{ren2024groundedsam}
Tianhe Ren, Shilong Liu, Ailing Zeng, Jing Lin, Kunchang Li, He~Cao, Jiayu Chen, Xinyu Huang, Yukang Chen, Feng Yan, Zhaoyang Zeng, Hao Zhang, Feng Li, Jie Yang, Hongyang Li, Qing Jiang, and Lei Zhang.
\newblock Grounded {SAM}: Assembling open-world models for diverse visual tasks.
\newblock \emph{arXiv preprint arXiv:2401.14159}, 2024.

\bibitem[Schuiveling et~al.(2025)Schuiveling, Liu, Eek, Breimer, Suijkerbuijk, Blokx, and Veta]{schuiveling2025puma}
Mark Schuiveling, Hong Liu, Daniel Eek, Gerben~E. Breimer, Karijn P.~M. Suijkerbuijk, Willeke A.~M. Blokx, and Mitko Veta.
\newblock A novel dataset for nuclei and tissue segmentation in melanoma with baseline nuclei segmentation and tissue segmentation benchmarks.
\newblock \emph{GigaScience}, 14:\penalty0 giaf011, 2025.

\bibitem[Sellergren et~al.(2025)Sellergren, Kazemzadeh, Jaroensri, Kiraly, Traverse, Kohlberger, Xu, Jamil, Hughes, Lau, et~al.]{sellergren2025medsiglip}
Andrew Sellergren, Sahar Kazemzadeh, Tiam Jaroensri, Atilla Kiraly, Madeleine Traverse, Timo Kohlberger, Shawn Xu, Fayaz Jamil, C{\'i}an Hughes, Charles Lau, et~al.
\newblock {MedGemma} technical report.
\newblock \emph{arXiv preprint arXiv:2507.05201}, 2025.

\bibitem[Wang et~al.(2022)Wang, Lu, Li, Tao, Guo, Gong, and Liu]{wang2022cris}
Zhaoqing Wang, Yu~Lu, Qiang Li, Xunqiang Tao, Yandong Guo, Mingming Gong, and Tongliang Liu.
\newblock {CRIS}: {CLIP}-driven referring image segmentation.
\newblock In \emph{Proceedings of the IEEE/CVF Conference on Computer Vision and Pattern Recognition (CVPR)}, pages 11686--11695, 2022.

\bibitem[Wu et~al.(2024)Wu, Jiang, Liu, Yuan, Bai, and Bai]{wu2024glee}
Junfeng Wu, Yi~Jiang, Qihao Liu, Zehuan Yuan, Xiang Bai, and Song Bai.
\newblock General object foundation model for images and videos at scale.
\newblock In \emph{Proceedings of the IEEE/CVF Conference on Computer Vision and Pattern Recognition (CVPR)}, pages 3783--3795, 2024.

\bibitem[Yang et~al.(2024)Yang, Yang, Zhang, Hui, Zheng, Yu, Li, Liu, Huang, Wei, et~al.]{yang2024qwen25}
An~Yang, Baosong Yang, Beichen Zhang, Binyuan Hui, Bo~Zheng, Bowen Yu, Chengyuan Li, Dayiheng Liu, Fei Huang, Haoran Wei, et~al.
\newblock Qwen2.5 technical report.
\newblock \emph{arXiv preprint arXiv:2412.15115}, 2024.

\bibitem[Yang et~al.(2022)Yang, Wang, Tang, Chen, Zhao, and Torr]{yang2022lavt}
Zhao Yang, Jiaqi Wang, Yansong Tang, Kai Chen, Hengshuang Zhao, and Philip H.~S. Torr.
\newblock {LAVT}: Language-aware vision transformer for referring image segmentation.
\newblock In \emph{Proceedings of the IEEE/CVF Conference on Computer Vision and Pattern Recognition (CVPR)}, pages 18155--18165, 2022.

\bibitem[Zhai et~al.(2023)Zhai, Mustafa, Kolesnikov, and Beyer]{zhai2023siglip}
Xiaohua Zhai, Basil Mustafa, Alexander Kolesnikov, and Lucas Beyer.
\newblock Sigmoid loss for language image pre-training.
\newblock In \emph{Proceedings of the IEEE/CVF International Conference on Computer Vision (ICCV)}, pages 11975--11986, 2023.

\bibitem[Zhang et~al.(2023)Zhang, Li, Zou, Liu, Li, Gao, Yang, and Zhang]{zhang2023openseed}
Hao Zhang, Feng Li, Xueyan Zou, Shilong Liu, Chunyuan Li, Jianfeng Gao, Jianwei Yang, and Lei Zhang.
\newblock A simple framework for open-vocabulary segmentation and detection.
\newblock In \emph{Proceedings of the IEEE/CVF International Conference on Computer Vision (ICCV)}, pages 1020--1031, 2023.

\bibitem[Zhao et~al.(2025)Zhao, Gu, Yang, Usuyama, Lee, Naumann, Gao, Crabtree, Abel, Moung-Wen, Piening, Bifulco, Wei, Poon, and Wang]{zhao2025biomedparse}
Theodore Zhao, Yu~Gu, Jianwei Yang, Naoto Usuyama, Ho~Hin Lee, Tristan Naumann, Jianfeng Gao, Angela Crabtree, Jacob Abel, Christine Moung-Wen, Brian Piening, Carlo Bifulco, Mu~Wei, Hoifung Poon, and Sheng Wang.
\newblock A foundation model for joint segmentation, detection and recognition of biomedical objects across nine modalities.
\newblock \emph{Nature Methods}, 22\penalty0 (1):\penalty0 166--176, 2025.

\bibitem[Zhu et~al.(2021)Zhu, Su, Lu, Li, Wang, and Dai]{zhu2021deformabledetr}
Xizhou Zhu, Weijie Su, Lewei Lu, Bin Li, Xiaogang Wang, and Jifeng Dai.
\newblock Deformable {DETR}: Deformable transformers for end-to-end object detection.
\newblock In \emph{International Conference on Learning Representations (ICLR)}, 2021.

\bibitem[Zou et~al.(2023)Zou, Dou, Yang, Gan, Li, Li, Dai, Behl, Wang, Yuan, Peng, Wang, Lee, and Gao]{zou2023xdecoder}
Xueyan Zou, Zi-Yi Dou, Jianwei Yang, Zhe Gan, Linjie Li, Chunyuan Li, Xiyang Dai, Harkirat Behl, Jianfeng Wang, Lu~Yuan, Nanyun Peng, Lijuan Wang, Yong~Jae Lee, and Jianfeng Gao.
\newblock Generalized decoding for pixel, image, and language.
\newblock In \emph{Proceedings of the IEEE/CVF Conference on Computer Vision and Pattern Recognition (CVPR)}, pages 15116--15127, 2023.

\end{thebibliography}
}

\end{document}